\documentclass[10pt,twocolumn,letterpaper]{article}

\usepackage[pagenumbers]{cvpr}      

\usepackage{soul}
\usepackage{multirow}
\usepackage{capt-of}
\usepackage{lipsum}
\usepackage{tabularx}
\usepackage{float}
\usepackage{placeins}
\usepackage{booktabs}
\usepackage{comment} 

\usepackage{cuted} 

\usepackage{currfile} 

\usepackage{caption} 
\definecolor{cvprblue}{rgb}{0.21,0.49,0.74}
\usepackage[pagebackref,breaklinks,colorlinks,allcolors=cvprblue]{hyperref}

\def\confName{CVPR}
\def\confYear{2027}

\title{Learning Expert Rating Distributions for Parkinson's Disease Motor Assessment}

\author{
Isha Chakraborty$^{1}$ \quad
Kushal Vyas$^{1}$ \quad
Yutong Taneff$^{2}$ \quad
Abdullah Yasir Yilmaz$^{3}$\\
Guha Balakrishnan$^{1}$ \quad
Nora Vanegas-Arroyave$^{2}$ \quad
Ashutosh Sabharwal$^{1}$\\[4pt]
$^{1}$Rice University \quad
$^{2}$Baylor College of Medicine \quad
$^{3}$Inspira Health Network\\
{\tt\small \{isha,kvyas,guha,ashu\}@rice.edu}\\
{\tt\small \{Yutong.Taneff,Nora.VanegasArroyave\}@bcm.edu}
\quad
{\tt\small yilmaza@ihn.org}
}

\begin{document}
\newcommand{\ic}[1]{\textcolor{orange}{ic: #1}}
\newcommand{\as}[1]{\textcolor{purple}{as: #1}}
\newcommand{\gb}[1]{\textcolor{cyan}{gb: #1}}
\newcommand{\kv}[1]{\textcolor{red}{kv: #1}}

\newcommand{\rev}[1]{\textcolor{blue}{ #1}}

\newcommand{\NUMPATIENTS}{48\ }
\newcommand{\NUMVIDEOS}{1,248\ }
\newcommand{\NUMRATINGS}{3,744\ }
\newcommand{\NUMTASKS}{13\ }
\newcommand{\NUMTASKCAT}{8\ }
\newcommand{\mds}{MDS-UPDRS-III\ }
\newcommand{\TASKCOMP}{visual task rating complexity\ }

\newcommand{\parq}{{\textsc{\textbf{PARQ}}}\xspace}
\maketitle
\begin{strip}
\centering
\includegraphics[width=\linewidth]{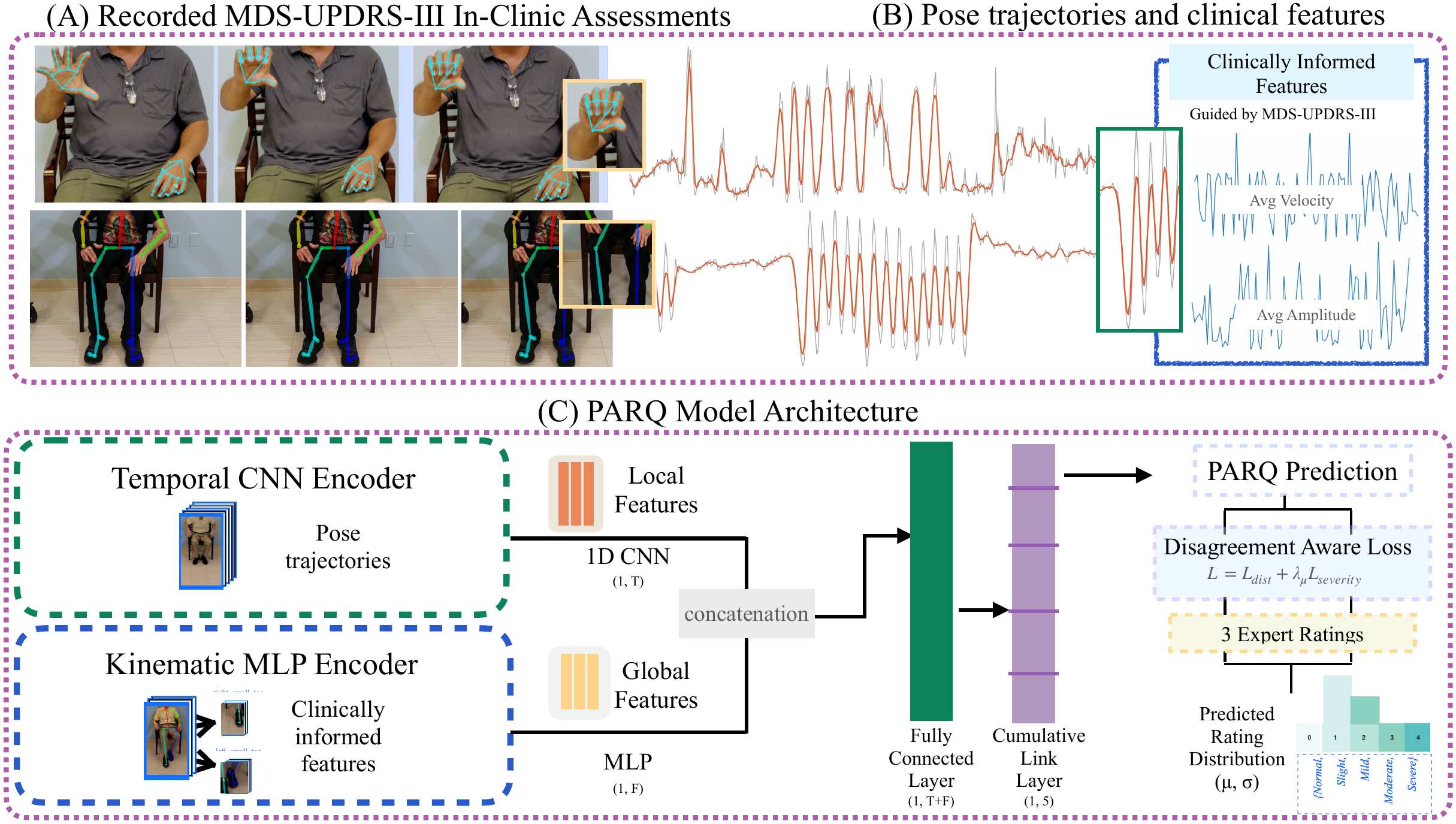}
\captionsetup{hypcap=false}
\captionof{figure}{\textbf{\parq overview.} (A) We record in-clinic \mds motor assessments and extract pose trajectories \cite{cao_openpose_2021}. (B) Task-specific motion signals and clinically informed kinematic features are derived by following by \mds rating guidelines. (C) \parq uses a dual-branch CNN-MLP, extracting local and global motion features, followed by a fully connected layer and cumulative link layer to predict an ordinal severity rating distribution over five severity classes (0-4). We propose a disagreement-aware objective to learn from three independent expert ratings to capture expected motor severity and inter-rater variability.}
\captionsetup{hypcap=true}
\label{fig:cover_fig}%
\end{strip}
\begin{abstract}

Clinical assessment of Parkinson's Disease (PD), the fastest-growing neurological disorder worldwide, relies on visual evaluation of patients performing standardized \mds motor tasks. However, a key challenge of vision-based in-clinic PD tests is that they typically require clinicians to combine multiple complex visual cues into a single ordinal score from 0 (Normal) to 4 (Severe). Despite standardized guidelines, experts may interpret and weigh these characteristics differently, resulting in inter-rater variability even when evaluating the same recording.
Recording the \mds assessments has motivated automated video-based severity estimation, yet existing methods typically learn from aggregated severity scores, overlooking expert disagreement. In this study, \parq, we provide the first systematic evaluation of expert rater variability in \mds visual assessments and uncover a consensus-complexity trade-off, in which expert agreement decreases with increasing visual rating complexity of a task. Second, we develop a novel multi-rater, distribution-aware loss that captures nuanced disagreements among expert ratings while preserving expected severity. Finally, we also learn a clinically informed neural network that leverages key movement characteristics from the \mds guidelines. We find that \parq captures expert disagreement beyond mean severity and learns task-dependent relationships between movement characteristics and predicted severity that align with \mds rating criteria. Overall, we demonstrate that \parq effectively captures the expert rating distribution while being the first framework to do so across \NUMTASKS \mds tasks, outperforms popular PD baselines, and provides highly accurate PD severity estimates, even when there is high expert disagreement. 

\end{abstract}    
\section{Introduction}


Modern clinical workflows rely on quantitative measurements such as imaging, blood tests, and physiological signals to monitor patient health and guide treatment. These instruments are valued for both what they measure and for their reliability, and are adopted only after rigorous benchmarking of accuracy, variance, and operating range. Many important clinical measurements, however, rely on human judgments of visual cues. Parkinson’s Disease (PD) is a particularly notable neurological disease relying on such measurements. PD is a progressive neurodegenerative disorder that primarily affects movement, with hallmark motor symptoms including tremor, rigidity, bradykinesia (slowness of movement), and gait impairment. Quantitative tests such as brain imaging play at most a supportive role in PD diagnosis, with care instead heavily relying on clinician-observed motor examinations. The gold standard instrument for assessing PD motor severity, disease progression, and treatment response is the Movement Disorder Society Unified Parkinson’s Disease Rating Scale (MDS-UPDRS)~\cite{goetz_movement_2007,goetz_mdsupdrs_2008}. The scale’s motor component, Part III (\mds), requires clinicians to score a battery of motor tasks on an ordinal scale from 0 (normal) to 4 (severe), as shown in Fig.~\ref{fig:cover_fig}.

A key challenge of vision-based clinical tests is that they typically require clinicians to combine multiple complex visual cues into a single ordinal score. For example, \emph{Finger Tapping} -- a task in the \mds -- must be judged simultaneously with respect to movement characteristics such as speed, amplitude, rhythm, and interruptions. This is a challenging visual assessment, in which the same movement is evaluated across several rating criteria to produce a single severity rating.  As a result, experts often disagree on that score despite standardized rating guidelines~\cite{goetz_mdsupdrs_2008, finding_mds_pdfoundation, pd_num_centers, pearson_care_2023, post_unified_2005, evers_measuring_2019, kenny_inter-rater_2024}, complicating the automation of these evaluations with computer vision. When experts disagree, which expert should serve as ground truth? A common remedy is to aggregate multiple ratings into a single aggregate score (e.g., mean, median, or majority vote) without modeling differences between raters~\cite{morinan_computer_2023, ornelas-vences_fuzzy_2017, mifsud_detecting_2024, abe_armswing_2021, liu_gait_2022, stricker_quantifying_2021}. Such approaches discard disagreement, which can itself carry clinical significance as ratings directly impact treatment ~\cite{martinez-garcia-pena_video-based_2025,levodopa_med_intervention, pagano_time--event_2025, benabid_dbs_2003, latourelle_large-scale_2017}.
\begin{figure}
    \centering
    \includegraphics[width=\linewidth]{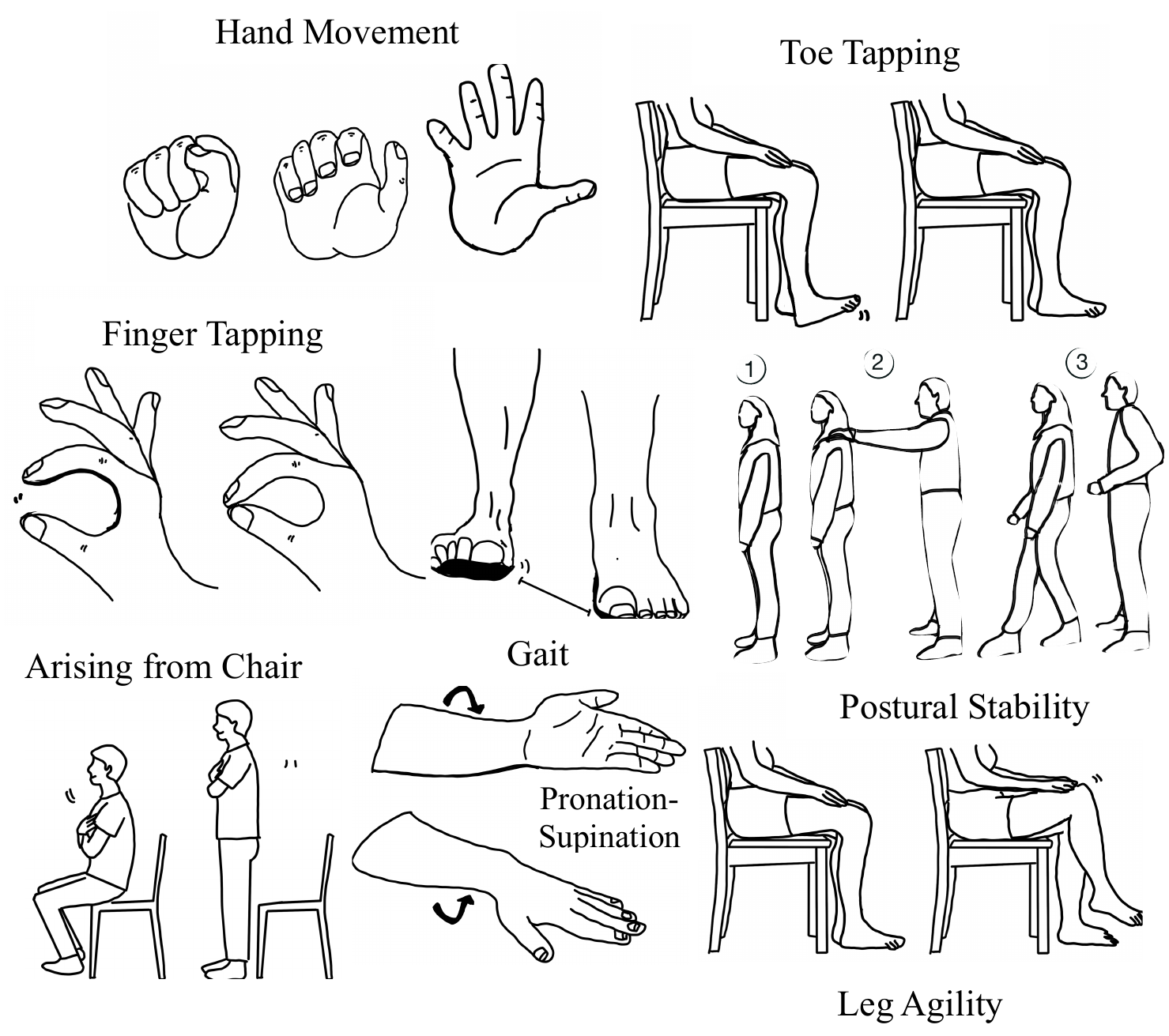}
    \caption{\textbf{Illustrations of the 8 \mds motor assessment tests in our study.} We consider eight categories of tests, \textit{Finger Tapping}, \textit{Hand Movement}, \textit{Pronation–Supination}, \textit{Toe Tapping}, \textit{Leg Agility}
    \textit{Arising from Chair}, \textit{Gait}, and \textit{Postural Stability}, yielding \NUMTASKS task-side assessments. Clinicians visually evaluate task-specific movement characteristics such as speed, amplitude, rhythm, decrement, and interruptions, and assign ordinal severity scores ranging from 0 (normal) to 4 (severe).}
    \label{fig:mds-tasks}
\end{figure}

In this study, we present the first systematic evaluation of expert rater variability in MDS-UPDRS-III, together with an clinically informed neural network that predicts task-specific expert rating distributions. These contributions are enabled by a unique new dataset we collected of 48 PD patients recorded performing \NUMTASKS \mds tasks (see Figure \ref{fig:mds-tasks}), both with and without dopaminergic medication during a single clinical visit (1,248 videos in total). Clinical practice typically relies on a single rater per exam, whereas in our dataset three experts independently rated every video, yielding 3,744 expert ratings.


Using this dataset, we first analyzed when experts disagree and discovered a \emph{consensus-complexity tradeoff}: expert consensus decreases as visual scoring complexity increases (see Fig. \ref{fig:interrater_var}), where complexity is the number of distinct motion aspects the MDS-UPDRS-III guideline requires raters to track simultaneously. Across motor tasks, visual task rating complexity is strongly associated with lower complete expert agreement ($\text{slope} = -6.7, R^2=0.86, p<0.001$). For example, experts exhibit higher agreement when evaluating \emph{Arising from Chair} which assesses the ability to stand independently and the difficulty of doing so, than \emph{Toe Tapping} which requires simultaneous assessment of speed, amplitude, rhythm, and interruptions.

Next, we develop \parq, a clinically informed neural network that learns the full ordinal distribution of expert ratings directly from video, jointly estimating severity and rater variability. \parq combines pose-derived motion trajectories with task-specific kinematic features motivated by the \mds guidelines. To our knowledge, \parq is the first work to predict expert rating distributions across \NUMTASKS tasks.

Finally, we evaluate how well \parq predicts expert motor severity and rating variability across tasks. We find that learning from individual expert ratings consistently improves prediction over majority-vote supervision across all \NUMTASKS tasks. Next, we demonstrate that \parq learns task-specific relationships between movement characteristics and predicted severity that align with \mds rating guidelines. Finally, we show that \parq generalizes well to two independent PD severity estimation datasets.

\section{Prior Work}
\label{sec:prior_work}

\subsection{Automated Video-Based Assessment}
Prior machine learning approaches have investigated automated assessment of PD motor symptoms using wearable sensors and video recordings \cite{morinan_computer_2023, ornelas-vences_fuzzy_2017, mifsud_detecting_2024, abe_armswing_2021, liu_gait_2022, stricker_quantifying_2021}. Video-based methods can support remote assessment via extraction of movement trajectories and relevant kinematic features. While many existing methods focus on distinguishing individuals with PD from healthy controls \cite{abe_armswing_2021, liu_gait_2022, wang_action_2013, langevin_park_2019, yang_fasteval_2024, noyce_predictpd_2017}, others estimate motor severity from a limited subset of tasks \cite{zarrat_ehsan_interpretable_2026, islam_using_2023, lu_quantifying_2021, saadatnia_vamp-pd_nodate}. More comprehensive efforts, such as TULIP \cite{kim_tulip_2024}, have introduced multi-camera recordings for all \mds tasks with clinical ratings from three neurologists, although their predictions also focused on a limited subset of tasks. These developments demonstrate the potential of video-based methods to quantify motor impairment while highlighting the use of multiple expert assessments. Despite these advances, existing approaches are formulated as single-severity prediction, as highlighted in a recent review by Martinez-Garcia-Pena et al \cite{martinez-garcia-pena_video-based_2025}. Even when multiple ratings are collected, they are consolidated into a combined score target.  

\subsection{Ordinal and Label Distribution Learning}
Ordinal regression methods account for the ordered structure of severity labels rather than treating them as independent classes. Cumulative-link models with learned thresholds~\cite{vargas_cumulative_2020} and rank-consistent binary classifiers such as CORAL~\cite{cao_coral_2020} to model ordinal classes. Other methods employ label distribution learning~\cite{yang_deep_2015} including mean-variance losses~\cite{pan_mean-variance_nodate}. While these approaches demonstrate the value of ordinal structure, many construct label distributions from single annotations. 

\subsection{Multi-Rater Learning}
In computer vision, multi-rater learning methods have been developed to estimate rater-specific biases, account for noisy labels, and learn distributions over multiple annotations~\cite{tanno_learning_2019, geng_label_nodate}. The value of preserving multiple annotations rather than collapsing into a single label has also been demonstrated in medical image analysis~\cite{ji_learning_2021}. Clinical uncertainty quantification methods also characterize uncertainty from data ambiguity and model limitations~\cite{kendall_what_2017}, while probabilistic segmentation methods learn distributions over plausible clinical annotations~\cite{kohl_probabilistic_2018}. 
While related, these approaches main address annotator variability in classification and segmentation, rather than learning rater distributions over ordinal clinical scores. 

For PD motor assessment, Lu et al~\cite{lu_quantifying_2021} incorporate ratings from multiple experts through rater confusion estimation to predict \textit{Gait} and \textit{Finger Tapping} severity, evaluated against majority-vote labels. Similarly, TULIP~\cite{kim_tulip_2024} collects multiple neurologist ratings but uses majority voting to derive ground truth labels. These studies aggregate severity scores rather than modeling a full distribution of expert ratings. Unlike these approaches, \parq learns from ratings provided from a consistent panel across assessments and investigates how clinical scoring criteria may relate to both severity and disagreement.



\section{Methods} 
\label{sec:methods}
We consider \NUMTASKS visually assessed \mds motor tasks (see Fig.~\ref{fig:cover_fig}a, Sec.~\ref{subs:dataset} and Supl. \ref{supp:dataset_descrip} for more details). 

For a specific motor-task from the \mds tests, we represent each video of patients performing the task by $\mathbf{V}_i$, which is independently rated by each of the $N$ experts, providing the an ordinal rating $y^k_i$, where $k \in [0,1,2,3,K-1]$. We define ``complete agreement'' when all 3 raters assign the same score, ``majority agreement'' when exactly 2 raters agree, and ``no agreement'' when all 3 assign different scores. Detailed dataset characteristics and inter-rater variability findings are discussed in Sec. \ref{subs:dataset}.

Our objective is to learn a disagreement-aware ordinal model \parq that predicts an instance-specific expert-rating distribution for each in-clinic video assessment for each of the \NUMTASKS \mds assessments and multiple expert ratings. We will first introduce \parq's model architecture, then its learning objective, and will conclude with its clinically informed kinematic features. 


\subsection{PARQ Overview and Architecture} 
\label{subs:problem}

We design \parq as a neural network that predicts the ordinal PD severity distribution $\mathbf{p}_{i}$ for a given video of a patient for one of the \mds motor assessments. As shown in Fig.~\ref{fig:cover_fig}, \parq uses a dual-branch neural network, $f(\cdot;\theta)$, the first being a 1D convolutional neural network (CNN) consisting of blocks of convolutional layers, batch normalization, and ReLU nonlinearities, designed to capture fine-grained, local temporal movement patterns for each task. In parallel, a multi-layer perceptron (MLP) consisting of blocks of linear layers followed by ReLU nonlinearities accepts key clinical kinematic features from the \mds guidelines, such as speed, amplitude, rhythm, and interruptions (discussed in Sec. \ref{subs:ci_motion_rep}). We concatenate features from both the CNN and the MLP branches, and pass them to a linear prediction layer to obtain a severity score $s$. Finally, we use a Cumulative Link layer proposed by~\cite{vargas_cumulative_2020,cao_coral_2020} to map the scalar severity score to $K=5$ ordered severity class probabilities vector $\mathbf{p}(s)$, where the classes or severities are monotonically increasing:
\begin{align}
\label{eq:parq_ordinal_equation}
    \mathbf{p}(s) \leftarrow s = f(V_t;\theta).
\end{align}
Specifically, the layer learns $K-1$ ordered thresholds or \emph{cut-points} that partition the continuous severity scale into $K$ ordinal regions. It computes cumulative class probabilities by applying a sigmoid function to the difference between each cut-point and predicted severity. Finally, individual class probabilities are recovered by through consecutive cumulative differences.

\begin{figure*}[t!]
\centering
\includegraphics[width=\textwidth]{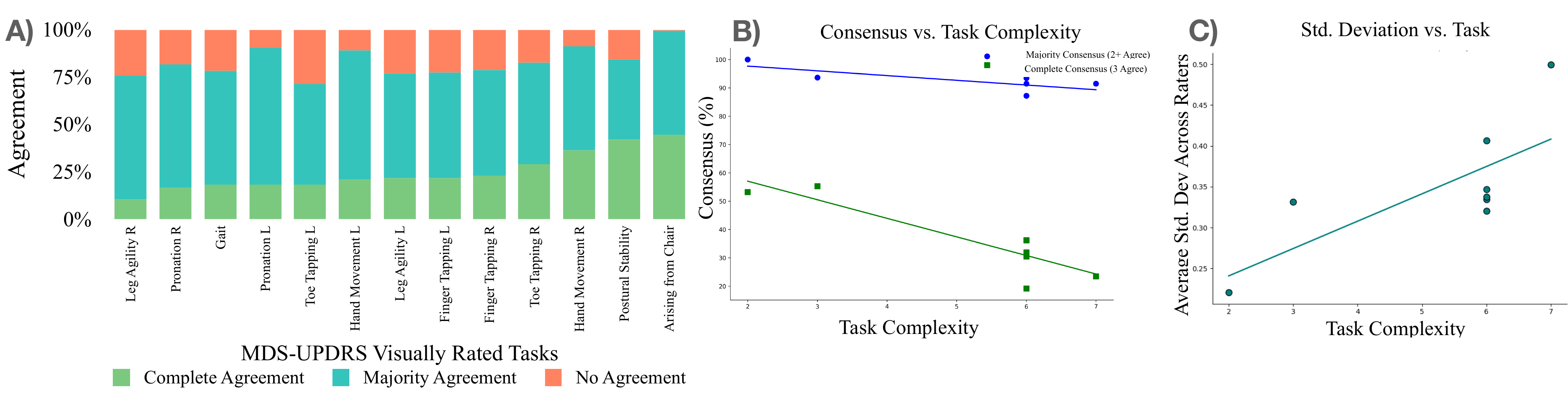} 
\caption{\textbf{Inter-rater variability among 3 expert raters across patients and tasks.} (A) The probability of complete agreement (three raters) is below 50\% on average. Majority agreement (two or more raters) is higher, approximately 70–75\%. (B) Each point represents a single \mds task category. Both full and majority agreement across three expert raters declines as the task complexity increases, highlighting the visual ambiguity of complex or overlapping movements. (C) Positive linear relationship between the average standard deviation of rater scores across patients and task complexity.}
\label{fig:interrater_var}
\end{figure*}

\subsection{Multi-Rater Distribution-Aware Loss Function}
We propose a training loss function that both encourages assigning probability mass according to the observed frequencies among expert ratings, and ensures that mean severity is accurately predicted. To handle the first case, we compute the cross entropy between the observed and predicted rating probability distributions: 
\begin{align}
\label{eq:dist_supervision_loss}
    \mathcal{L}_{\mathrm{dist}} =
-\frac{1}{N} \sum_{i=1}^{N}
\sum_{k=0}^{4}q_i(k)\log p_i(k),
\end{align}
where $q_i(k)$ is the ordinal severity distribution for each severity level $k$, across $N$ raters. 

To handle the second case, we apply a Huber loss function between the predicted mean severity $(\hat{\mu}_i)$ and the mean expert rating $(\mu_i)$:
\begin{align}
    \label{eq:expected_sev_loss}
    \mathcal{L}_{\mu}
=\frac{1}{N}\sum_{i=1}^{N}
\rho_\beta(\hat{\mu}_i-\mu_i),
\end{align}
where $(\mu_i=\sum_{k=0}^{4}kq_i(k))$ and ($\rho_\beta)$ denotes the Huber (SmoothL1) penalty. The final training objective combines both terms with $(\lambda_{\mu})$ as a hyperparameter
\begin{align}
\label{eq:joint_obj}
    \mathcal{L}_{\mathrm{total}} =
\mathcal{L}_{\mathrm{dist}}+
\lambda_{\mu}\mathcal{L}_{\mathrm{\mu}}.
\end{align}
A detailed derivation of the multi-rater distribution-aware loss function is provided in the Supplementary Material. 

\subsection{Clinically Motivated Motion Features} 
\label{subs:ci_motion_rep}

For each task, we construct task-specific motion features to capture clinically relevant movement characteristics guided by the \mds guidelines. We discuss how these features are used as input to \parq in Sec.\ref{subs:problem}.

\textbf{Pose estimation and automatic task localization.} We extract anatomical keypoints from each video using RTMPose~\cite{jiang_rtmpose_2023}, only retaining detections with confidence scores above 0.5. Our video recordings include relevant patient motor task executions and irrelevant non-task actions such as post-assessment interactions, so we automatically detect task execution segments from joint motion trajectories. We pad extracted sequences to a fixed temporal length, with preprocessing parameters held constant across participants.

\textbf{Task-specific motion signals and features} From the pose trajectories, we isolate joints relevant to each \mds task based on the rating guidelines. For example, we represent \textit{Finger Tapping} by thumb–index fingertip distance, \textit{Hand Movement} by fingertip-to-palm distances, and \textit{Leg Agility} by vertical knee displacement. We then extract clinically informed kinematic features informed by \mds scoring criteria (task-specific signals and features discussed in Suppl. Sec.~\ref{supp:kinematic_features}).

\subsection{Model Training and Inference}
We train task-specific models for each \mds task using a shared architecture, with left- and right-sided performances of the same motor task modeled jointly. We partition our data splits at the patient level to prevent recordings from the same participant appearing across training, validation, and test sets. At inference, the model predicts the five-level severity distribution from videos without expert ratings. 



\section{Experiments and Results}


\begin{table*}[t]
\centering
\caption{\textbf{Parkinson's ordinal severity estimation results.} \parq outperform baseline models on clinically relevant metrics (Within-one accuracy), Disagreement-Aware accuracy, and widely used ordinal classification metrics, such as Ranked probability score (RPS). \parq also achieves strong predicted expected severity, as measured by ES-MAE, with tighter bounds, as reported in std. deviation MAE. \textit{Finger Tapping, Hand Movement, Pronation-Supination, Toe-Tapping, Leg Agility} are all assessed bilaterally. Best and second-best results are highlighted in green
and yellow, respectively, for each metric and task.  Dashes (-) indicate that the baseline method does not support evaluation, as many baselines are designed for a subset of \mds tasks.} 
\label{tab:parq_main_results}

\begingroup
\footnotesize
\setlength{\tabcolsep}{4pt}
\setlength{\fboxsep}{0.5pt}
\renewcommand{\arraystretch}{0.88}

\newcommand{\best}[1]{%
  \colorbox{green!20}{\textbf{#1}}}
\newcommand{\second}[1]{%
  \colorbox{yellow!25}{\textbf{#1}}}

\begin{tabular*}{\textwidth}{
@{\extracolsep{\fill}}lcccccccc@{}}
\toprule
\textbf{Model} &
\shortstack{\textbf{Finger}\\\textbf{Tapping}} &
\shortstack{\textbf{Hand}\\\textbf{Movement}} &
\shortstack{\textbf{Pronation--}\\\textbf{Supination}} &
\shortstack{\textbf{Toe}\\\textbf{Tapping}} &
\shortstack{\textbf{Leg}\\\textbf{Agility}} &
\shortstack{\textbf{Arising}\\\textbf{Chair}} &
\textbf{Gait} &
\shortstack{\textbf{Postural}\\\textbf{Stability}} \\
\midrule

& \multicolumn{8}{c}{\textbf{RPS $\downarrow$}} \\ \cmidrule{2-9}
CNN
& 0.449 & 0.284 & 0.388 & 0.336
& 0.386 & 0.422 & 0.383 & 0.800 \\

MLP
& 0.424 & 0.293 & 0.358 & 0.331
& 0.312 & 0.284 & 0.262 & 0.770 \\

Majority Vote
& 0.17 & 0.14 & 0.16 & 0.14
& 0.15 & 0.11 & 0.16 & 0.28 \\

\parq
& \best{0.15} & \best{0.12} & \best{0.13}
& \best{0.12} & \best{0.13} & \best{0.10}
& \best{0.14} & \best{0.23} \\

\midrule

& \multicolumn{8}{c}{
\textbf{Disagreement-Aware Accuracy $\uparrow$}} \\ \cmidrule{2-9} 
CNN
& 68.9 & 78.9 & 76.7 & 81.1
& 70.6 & 73.3 & 66.3 & 62.4 \\

MLP
& 76.7 & 82.2 & 82.2 & 82.8
& 80.0 & 82.2 & 81.4 & 69.4 \\









Majority Vote
& 38.0 & 36.0 & 38.0 & 43.0
& 42.0 & 47.0 & 41.0 & 26.0 \\

\parq
& \best{81.0} & \best{94.0} & \best{90.0}
& \best{93.0} & \best{86.0} & \best{91.0}
& \best{87.0} & \best{74.0} \\

\midrule

& \multicolumn{8}{c}{
\textbf{Within-one Accuracy (\%) $\uparrow$}} \\ \cmidrule{2-9} 
CNN
& 68.9 & 87.8 & 72.2 & 83.3
& 71.1 & 74.4 & 77.9 & 49.4 \\

MLP
& 72.8 & 86.7 & \best{80.5} & 86.7
& 81.1 & 86.7 & 88.4 & 41.2 \\



Ehsan et al.  (RF multiclass)~\cite{zarrat_ehsan_interpretable_2026}
& 63.43 & -- & -- & -- & -- & -- & -- & -- \\


Guarin et al. (multiclass) \cite{guarin_characterizing_2024}
& 64.18 & -- & -- & -- & -- & -- & -- & -- \\


Islam et al.(LightGBM) \cite{islam_using_2023}
& 68.66 & -- & -- & -- & -- & -- & -- & -- \\

Saadatnia et al.  (RF) \cite{saadatnia_vamp-pd_nodate}
& 65.56 & 83.33 & 78.33 & 78.33
& 73.89 & -- & 76.74 & -- \\

OF-DDNet(adapted) (CNN) \cite{lu_quantifying_2021}
& 26.30 & -- & -- & --
& -- & -- & 46.3 & -- \\

Qwen3-VL\cite{bai_qwen3-vl_2025} (zero-shot)
& 60.3 & 66.7 & 56.3 & 42.6
& 65.6 & 91.3 & 86.0 & 62.1 \\

\parq
& \best{89.0} & \best{95.0} & \second{79.0}
& \best{95.0} & \best{88.0} & \best{93.0}
& \best{87.0} & \best{74.0} \\

\midrule

& \multicolumn{8}{c}{
\textbf{Binary Classification Accuracy (\%) $\uparrow$*}} \\ \cmidrule{2-9} 
Morinan~\cite{morinan_computer_2023} (RF)
& 44.0 & 43.0 & 40.0 & 44.0
& 52.0 & -- & -- & -- \\

\parq (binary)
& \best{67.0} & \best{73.0} & \best{77.0}
& \best{75.0} & \best{80.0}
& -- & -- & -- \\

\midrule

& \multicolumn{8}{c}{\textbf{ES-MAE $\downarrow$}}\\ \cmidrule{2-9} 
CNN
& 0.77 & \best{0.56} & 0.73 & 0.63
& 0.72 & 0.66 & 0.67 & 1.25 \\

MLP
& 0.76 & 0.58 & 0.65 & 0.59
& 0.62 & 0.49 & 0.47 & 1.22 \\



Ehsan et al. \cite{zarrat_ehsan_interpretable_2026}(RF multiclass)
& 0.83 & -- & -- & -- & -- & -- & -- & -- \\

Guarin et al. \cite{guarin_characterizing_2024}(multiclass)
& 0.78 & -- & -- & -- & -- & -- & -- & -- \\


Islam et al. \cite{islam_using_2023}(LightGBM)
& 0.76 & -- & -- & -- & -- & -- & -- & -- \\

Saadatnia et al. \cite{saadatnia_vamp-pd_nodate} (RF)
& 0.81 & 0.63 & 0.67 & 0.66
& 0.70 & -- & 0.70 & -- \\

Sabo et al. \cite{sabo_estimating_2022}(CNN)
& -- & -- & -- & -- & -- & -- & 0.63 & -- \\

OF-DDNet(adapted) (CNN) \cite{lu_quantifying_2021}
& 0.81 & -- & -- & --
& -- & 0.49 & -- & -- \\

Majority Vote
& 0.78 & 0.64 & 0.69 & 0.62
& 0.67 & 0.54 & 0.69 & 1.22 \\

\parq
& \best{0.72} & \second{0.57} & \best{0.56}
& \best{0.56} & \best{0.60} & \best{0.48}
& \best{0.50} & \best{0.71} \\

\midrule

& \multicolumn{8}{c}{\textbf{SD-MAE $\downarrow$}} \\ \cmidrule{2-9} 
CNN
& 0.70 & 0.56 & 0.74 & 0.69
& 0.60 & 0.63 & 0.56 & 0.99 \\

MLP
& 0.73 & 0.60 & 0.69 & 0.79
& 0.6 & 0.62 & 0.48 & 1.05 \\

Majority Vote
& 0.62 & 0.64 & 0.69 & 0.62
& 0.67 & 0.54 & 0.69 & 1.22 \\

\parq
& \best{0.56} & \best{0.43}
& \best{0.46} & \best{0.57}
& \best{0.48} & \best{0.46}
& \best{0.35} & \best{0.85} \\

\bottomrule
\end{tabular*}
\endgroup
\end{table*}


\subsection{Clinical Dataset and Multi-Rater Annotations} \label{subs:dataset}

We collected clinical video recordings of 48 patients with Parkinson's disease, each performing 13 \mds tasks across 8 motor task categories. Assessments were performed in ON and OFF medication states.  The study was conducted in accordance with institutional and national ethical standards 
and participants provided written informed consent. Further detailes are provided in Supplementary  Sec. \ref{supp:dataset_descrip}. 

\noindent\textbf{Expert rater annotations.} Each video was independently evaluated by three expert raters using the \mds guidelines, assigning an ordinal score from $0 \text{ (normal) } - 4 \text{ (severe)}$. The dataset contains \NUMVIDEOS videos and \NUMRATINGS individual ratings.

\subsection{Consensus-complexity tradeoff} \label{subs:c-c-tradeoff}
In Fig. \ref{fig:interrater_var}, we illustrate inter-rater variability for three expert raters across \NUMTASKS \mds assessments. We find systematic disagreement among raters, with complete agreement occurring less than $50\%$ of the time. Majority agreement (i.e., when exactly 2 raters agree) occurs $\approx 70\%$ of the time. Furthermore, we uncover an inverse relationship between inter-rater agreement and the visual task rating complexity of a \mds task (see Fig. \ref{fig:interrater_var}). Specifically, we define visual task rating complexity as the number of distinct movement characteristics specified in the \mds guidelines. Tasks range in complexity from \textit{Arising from Chair} which involves assessment of arm use and difficulty rising and \textit{Gait} which requires integration of several characteristics, including stride amplitude, walking speed, foot clearance, turning, and arm swing. Furthermore, as observed in Figures~\ref{fig:interrater_var}B and~\ref{fig:interrater_var}C, across tasks, higher  complexity was associated with decreasing complete agreement, $slope = -6.7, (R^2=0.86), (p<0.001)$, and majority agreement, $slope = -1.67, (R^2=0.51), (p=0.045)$. Average expert rating standard deviation also increased with task complexity, $slope = 0.03, (R^2=0.55), (p=0.035)$. The consensus-complexity tradeoff  reveals that tasks requiring evaluation of more visual movement characteristics exhibit lower expert agreement.

\subsection{Predicting Expert Rating Distributions}\label{subs:pred_rating_dist}
Table~\ref{tab:parq_main_results} reports \parq's prediction of ordinal severity rating distribution across \mds tasks. We evaluate \parq on standard metrics such as Ranked probability score (RPS), a widely used metric in ordinal classification, mean absolute error (MAE) for expected severity, and clinically relevant metrics such as ``Within-One`` accuracy, which represents the percentage of predictions within one severity level of the mean expert severity rating~\cite{morinan_computer_2023, yu_clinically_2023, lin_mds_2022, lu_quantifying_2021,rupprechter_clinically_2021, jeon_automatic_2017, morinan_computer-vision_2022, rigas_assessment_2012, lang_multi-layer_2019, sarapata_video-based_2023, xu_improving_2025, hsu_movement_2024, ma_remote_2023} 
However, we note that for high-consensus tasks (e.g., \textit{Arising from Chair}), ``Within-one`` is overly permissive, while for low-consensus tasks (e.g., \textit{Gait}) it is overly strict. We also propose a ``Disagreement-Aware`` accuracy, which represents the percentage of recordings for which the target mean severity falls within the predicted distribution's mean $\pm$ one standard deviation ($\mu \pm \sigma$). Our proposed metric tightens for high-agreement tasks and relaxes for low-agreement tasks, aligning evaluations with task-dependent rater variability. \newline \textbf{Baselines:} We consider widely adopted methods for visual PD diagnosis such as Random forests~\cite{morinan_computer_2023, saadatnia_vamp-pd_nodate}, standard CNN and MLP PD baselines adopted from~\cite{zarrat_ehsan_interpretable_2026,guarin_characterizing_2024, islam_using_2023, sabo_estimating_2022, lu_quantifying_2021}, and, more recently, the relevant zero-shot Qwen-3~\cite{bai_qwen3-vl_2025} vision-language model. Hyperparameters for all baseline methods have been tuned to ensure strong, faithful performance on our data.



\textbf{Severity prediction across motor tasks}. \parq achieves high clinically relevant ``Within-one accuracy'', significantly outperforming baseline models, across the 8 \mds motor tasks (see Table~\ref{tab:parq_main_results}). For lower task complexity assessments such as \textit{Hand Movement} and \textit{Arising from Chair}, \parq achieves $95\%$ ``Within-one accuracy,'' while tasks such as \textit{Gait} and \textit{Pronation-Supination}, which are visually complex to rate, achieve a Within-one accuracy of $87\%$ and $79\%$, respectively. Furthermore, we also find \parq significantly outperforms baselines in our proposed ``Disagreement-aware accuracy, '' . We find that the ground-truth expected severity falls within 1 standard deviation of \parq's expected severity, indicating that \parq predicts the expected severity score with high accuracy, even amid disagreement across raters. On a more standard basis, we find \parq to achieve low RPS, indicating that \parq provides well-calibrated and high-accuracy predictions of expected severity across the continuous ordinal scale. We also demonstrate that \parq-derived composite ratings (aggregated task-specific predictions) generally followed the average expert rating, including cases with substantial inter-rater variability (see Supplementary Sec. \ref{fig:composite_scores}).



\begin{figure}[ht]
        \centering
        \includegraphics[height=0.45\linewidth]{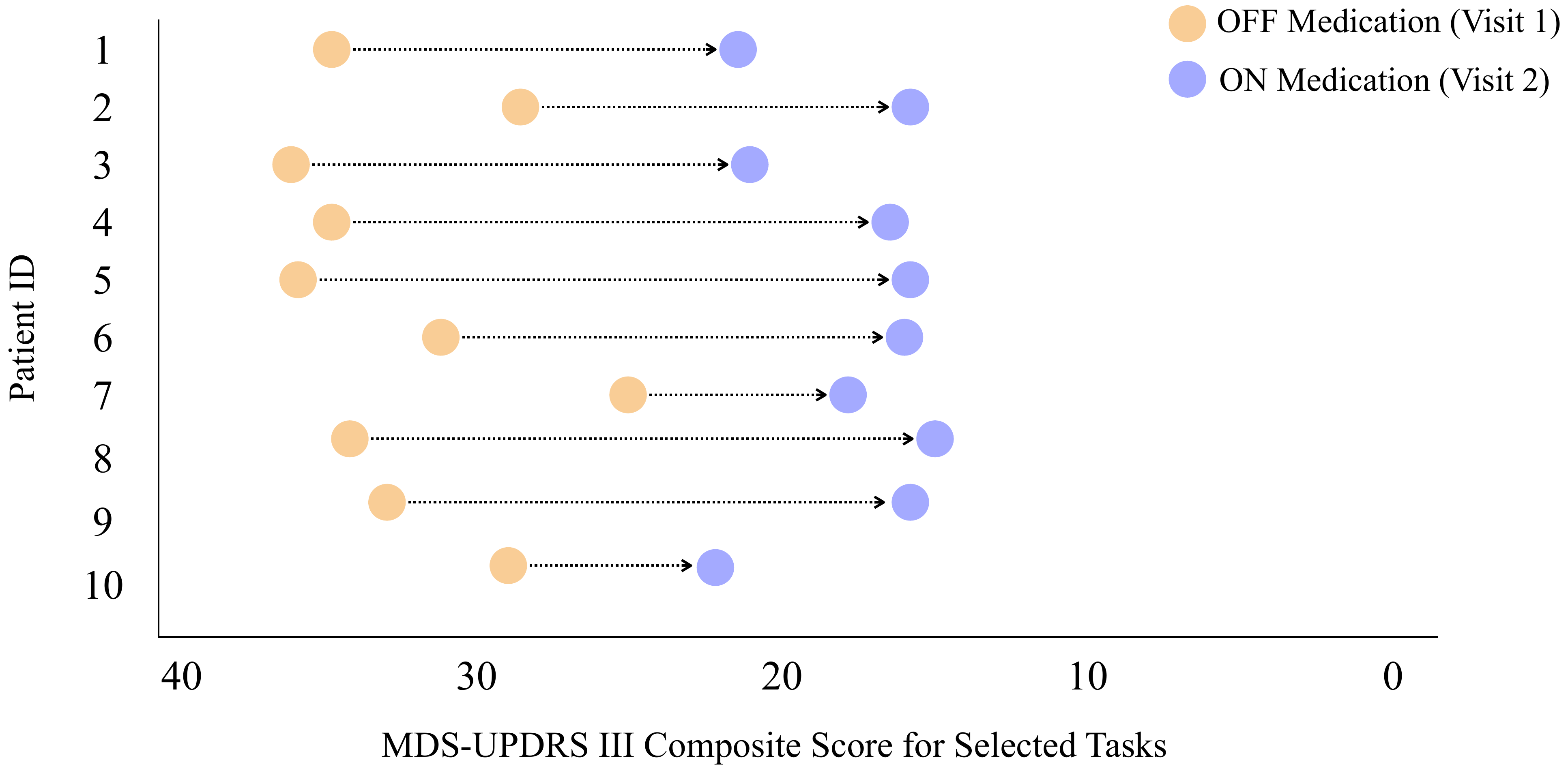}
        \caption{\textbf{\parq Predictions Align with Expected Medication State.} We demonstrate predicted total motor severity scores for each patient in the OFF- to ON-medication condition. Patients 1-10 represent the test set of all patients. Arrows point from the OFF-medication prediction (blue) to the ON-medication prediction (green). For all patients, the predicted severity decreases in the ON medication state, reflecting the expected clinical improvement and demonstrating that the model is sensitive to capture the typical therapeutic effect of dopaminergic treatment.
        }
        \label{fig:med_effect_arrow}
\end{figure}

\textbf{Severity prediction in ON and OFF medication states
}
For PD patients, we expect motor severity to be lower when a patient is ON medication due to dopaminergic treatment response. We report performance stratified by medication state as discussed in Supplementary Sec. \ref{supp:on_off}, with average Within-one accuracy of 91\% in OFF-medication and 83\% in ON-medication.  We also find that medication-stratified composite ratings were consistent with the expected direction of dopaminergic treatment response as shown in Fig. \ref{fig:med_effect_arrow}. 
\begin{figure}
    \centering
\includegraphics[width=1\columnwidth]{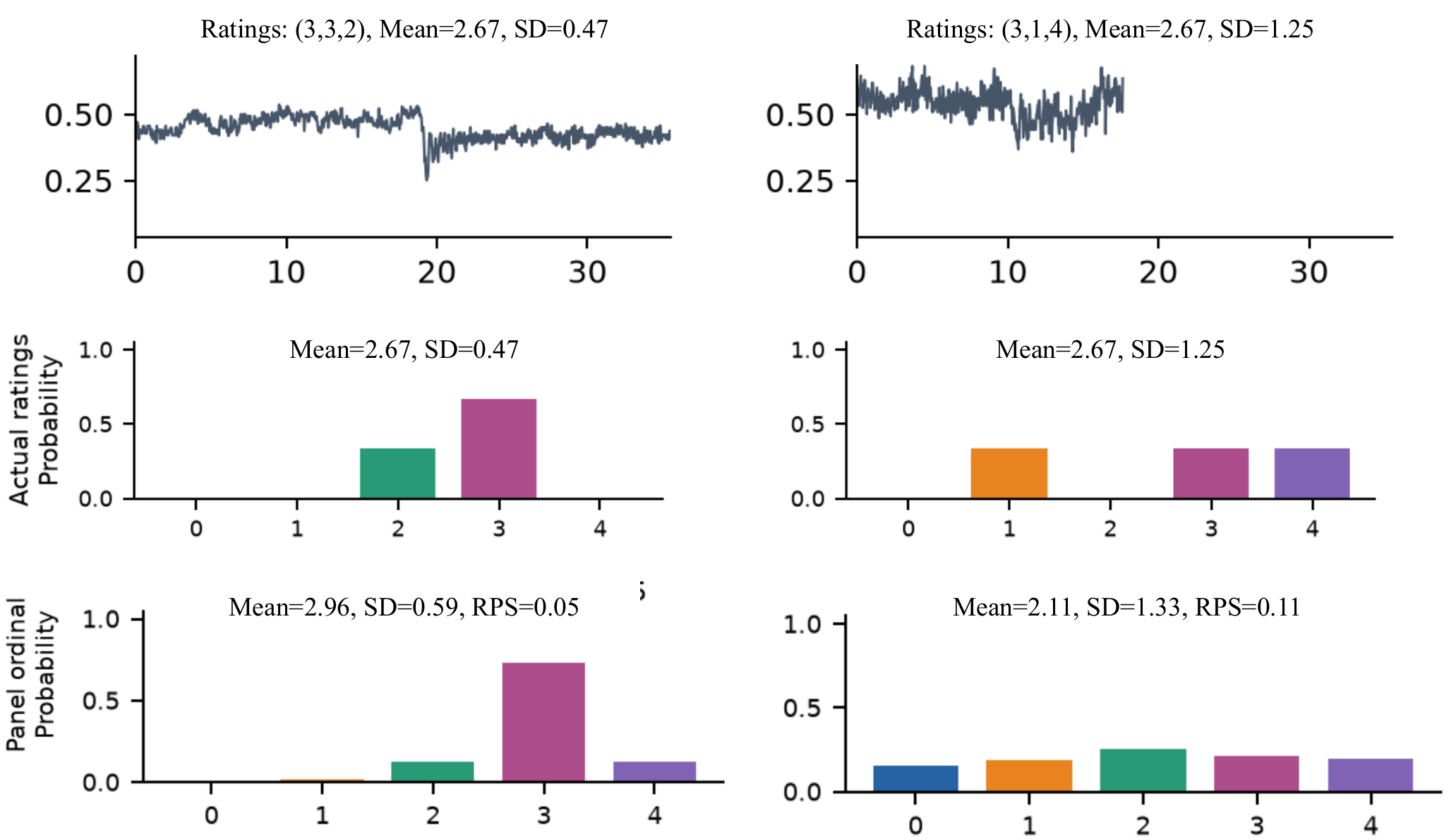} 
\caption{\textbf{\parq predicts video-specific expert disagreement despite identical mean severity.} Two \textit{Toe Tapping} videos illustrate motion signals, empirical expert rating distributions, and \parq predicted distributions. \parq predicts a narrower distribution for the low-disagreement recording and broader for the high-disagreement recording.}
\label{fig:toe_tap_matched_sev}
\end{figure}

\textbf{Expert rating distributions capture variability beyond mean severity}. We examine recordings from the \textit{Toe Tapping} task to investigate whether \parq predicts recording-specific differences in disagreement (see Fig. \ref{fig:toe_tap_matched_sev}). Two recordings with identical mean expert severity exhibited substantially different rating distributions. Expert ratings of (3,3,2) and (3,1,4) yielded observed SDs of 0.47 and 1.25, respectively. \parq predicted standard deviations of 0.59, 1.33, respectively, capturing differences in rating variability despite identical observed mean severity, illustrating \parq predicts recording-specific disagreement that cannot only be represented by mean severity.

\subsection{Multi-rater supervision improves prediction of expert ratings} \label{subs:multi-rater}
 We investigate whether preserving individual expert ratings during training improves predictive performance compared with conventional aggregated rating supervision. Using the same architecture, we compare majority-vote supervision with \parq's disagreement-aware objective and evaluate both against conventional maching learning baselines (see Table \ref{tab:parq_main_results}). \parq achieves lower ranked probability score (RPS) and ES-MAE than majority-vote supervision across all \NUMTASKS \mds tasks, demonstrating improved ordinal distribution prediction. Our experiments demonstrate the value of preserving individual expert ratings during training and highlight the importance of evaluating both predictive severity and learned rating distributions. Specifically, multi-rater supervision improves learning of expert rating distributions while maintaining mean severity prediction.  

\subsection{\parq learns clinically interpretable movement characteristics} \label{subs:interp_results}
\begin{figure}
    \centering
        \includegraphics[width=1\columnwidth]{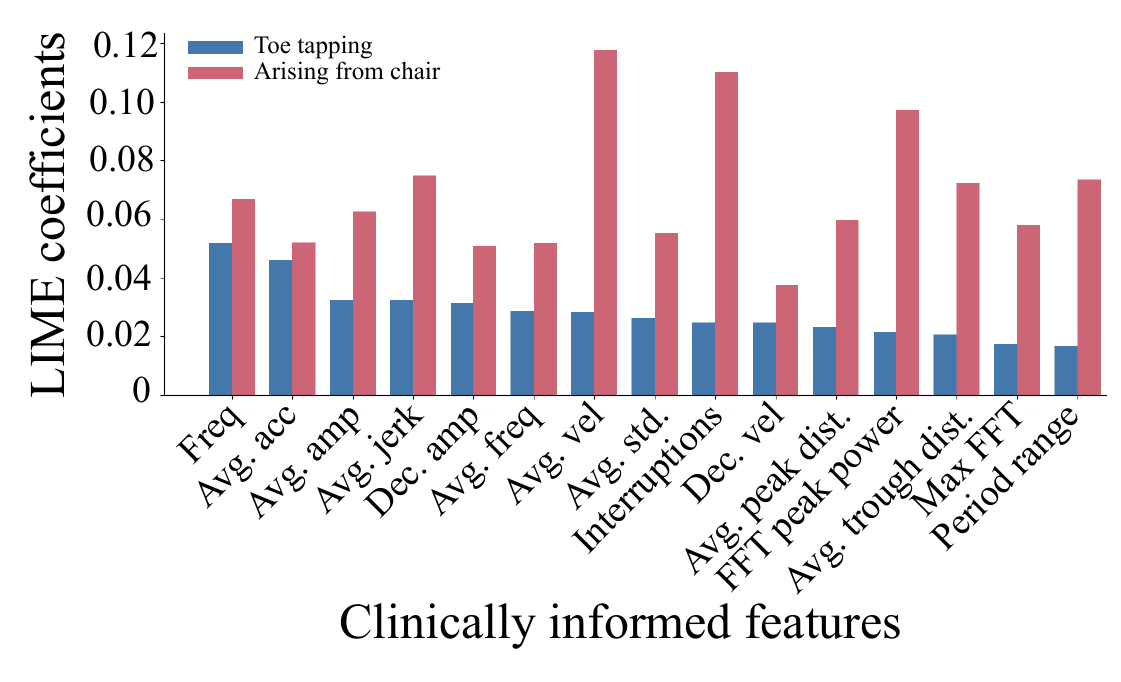}
        \caption{\textbf{LIME Analysis reveals task-dependent feature sensitivity.} We apply Local Independent Model-agnostic Explanations (LIME)\cite{ribeiro2016whyitrustyou} to  characterize the sensitivity of \parq's severity predictions to clinically informed kinematic features. Bars represent the mean absolute LIME coefficients, aggregated across samples, with larger values indicating greater local sensitivity. \textit{Arising from Chair} exhibits particularly high sensitivity to average velocity and interruptions, while \textit{Toe Tapping} shows smaller, more uniform feature sensitivities to Frequency and Average Acceleration.}
        \label{fig:diff_feature_interp}
\end{figure}

\begin{figure}
    \centering
        \includegraphics[width=\columnwidth]{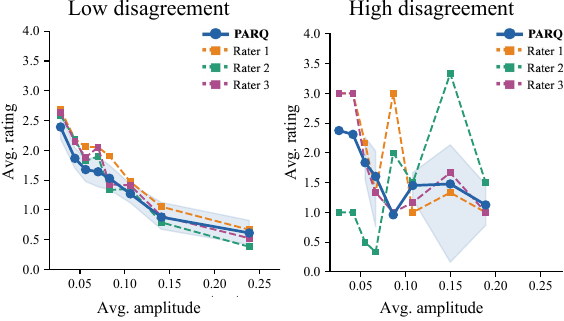}
        \caption{
        \textbf{\parq captures the relationship between movement amplitude and motor severity, with greater prediction variability in high-disagreement cases.} Predicted mean severity (blue) and individual expert ratings are shown against average movement amplitude for Leg Agility, stratified by low-disagreement and high-disagreement cases. \parq follows the expert severity trend, with closer agreement in low-disagreement cases. Shaded regions indicate prediction variability.
        }
        \label{fig:leg_agility_pred_sev_interp}
\end{figure}

We use LIME \cite{ribeiro2016whyitrustyou} to investigate whether \parq learns task-specific relationships between clinically informed kinematic features and predicted severity. \textit{Arising from Chair} shows the greatest sensitivity to average velocity and interruptions, while \textit{Toe Tapping} shows smaller, more uniform feature sensitivities to Frequency and Average Acceleration (see Fig. \ref{fig:diff_feature_interp}). We show that \parq learns task-specific movement characteristics consistent with \mds rating criteria. For \textit{Leg Agility}, we found that increasing movement amplitude shifts predicted probability toward lower severity levels (see Fig. \ref{fig:leg_agility_pred_sev_interp}), aligned with \mds rating criteria that links reduced amplitude to greater impairment. However, no single feature consistently explains expert disagreement across tasks (see Supp. Sec. \ref{supp:clinical_interp}).

\subsection{External Validation Across Independent Parkinson's Disease Datasets} \label{subs:external_data}
We evaluate \parq on two independent \textit{Finger Tapping} datasets with  different annotation structures: single-rater HUBU-FIS \cite{amo-salas_hubu-fis_2025} (234 recordings) and multi-rater ROC-HCI \cite{islam_using_2023} (features from 489 recordings). Models were trained and evaluated separately on each dataset using patient-held-out splits. \parq achieves an ES-MAE of 0.503 and 95.7\% within-one accuracy on HUBU-FIS, and ES-MAE of 0.545 and 92.4\% disagreement aware accuracy on ROC-HCI (see Table \ref{tab:external_validation}), Thus, we demonstrate that \parq can estimate severity across independent recording cohorts with different rating structures.

\begin{table}[t]
\centering
\caption{\textbf{External validation of \parq on independent
Parkinson's Disease datasets.} We report within-one severity accuracy for HUBU-FIS (single rater) and disagreement-aware accuracy for ROC-HCI (3 raters). }
\small
\begin{tabular*}{\columnwidth}{@{\extracolsep{\fill}}lcc@{}}
\toprule
\textbf{Dataset} & \textbf{ES-MAE} $\downarrow$ &
\textbf{Accuracy (\%)} $\uparrow$ \\
\midrule
HUBU-FIS & 0.503 & 95.7 \\
ROC-HCI  & 0.545 & 92.4 \\
\bottomrule
\end{tabular*}

\label{tab:external_validation}
\end{table}

\section{Discussion and Conclusion}


Despite advances in automated video-based PD motor assessment, existing approaches largely assume a single ground-truth severity label, overlooking the inherent variability in expert clinical ratings. We introduce \parq, a clinically informed neural network that learns from multiple expert ratings to predict both motor severity and the distribution of expert ratings. 

A critical insight of our work is that inter-rater agreement is strongly associated by task complexity (as shown in Fig. \ref{fig:interrater_var}) with \mds items requiring simultaneous evaluation of multiple movement cues exhibiting observably lower agreement. Two possible explanations are that tracking multiple movement cues simultaneously may increase inter-rater variability and that the qualitative nature of \mds guidelines may lead raters to interpret movement differently. These are hypotheses that require further investigation, and testing these are outside of the scope of our study. However, task complexity does not fully explain expert disagreement as recordings of the same task with identical mean severity can have substantially different rating distributions.
Our results demonstrate that preserving individual expert ratings during training can aid in predicting expected severity within an expert rating distribution. Our feature-sensitivity analyses also demonstrates that \parq learns clinically plausible relationships between movement characteristics and predicted severity. Further clinician-guided studies are needed to explore which visual criteria contribute to differences in expert ratings. 

We note several limitations. Firstly, we currently focus on the visually assessed tasks that can be reliably captured using short, structured routine clinical videos and do not address components such as rigidity, speech, or tremor at rest. Extending to these assessments may require additional sensing modalities or recording conditions. Our primary dataset was collected at a single clinical center, with 48 patients and three expert raters per recording, limiting the representation of broader clinical judgment. Although our external evaluations demonstrate severity prediction on independent PD cohorts, these evaluations were limited to \textit{Finger Tapping}. Additionally, pose-derived movement features may omit contextual information and depth cues relevant to clinical assessment. 

Overall, our findings demonstrate the importance of preserving expert disagreement when developing automated clinical assessment systems. By modeling the distribution of expert ratings rather than a single aggregate rating,
\parq provides a framework for disagreement-aware motor assessment, with broader implications for visually assessed clinical scoring systems.
\\
\\
\textbf{Acknowledgments} We are grateful to all the patients who consented to the use of their clinical video data for this and future analyses.
We thank Allie Reynolds, Nora Abu-Hamdan, and Morgan Carpenter for their essential contributions to study coordination. We also thank Kelvin P.D. for facilitating the secure transfer of video data. The authors would also like to acknowledge support from a fellowship from the Gulf Coast Consortia on the NLM Training Program in Biomedical Informatics and Data Science T15LM007093 (I.C.). 
\\
\\
\textbf{LLM usage statement:} We used OpenAI's ChatGPT and Google's Gemini to assist with language editing and refinement of author-written text. We used OpenAI's ChatGPT for code generation and debugging. All outputs were reviewed and verified by the authors. No LLMs were used for related work and citations, dataset creation or annotation, or developing research ideas, hypotheses, and conclusions. The authors take full responsibility for all submitted content.



{
    \small
    \bibliographystyle{ieeenat_fullname}
    \bibliography{main}
}

\clearpage
\setcounter{page}{1}
\maketitlesupplementary

\section{Dataset Description} \label{supp:dataset_descrip}

We use clinical video recordings of standardized \mds motor tasks as shown in Figure \ref{fig:mds-tasks}. The dataset included videos from 48 patients (26 Male, 22 Female, Mean Age of $66.35 \pm 8.63$ years) for \NUMTASKS \mds tasks who met established clinical diagnosis criteria for PD and were being considered for deep brain stimulation surgery. Participant demographics are
summarized in Suppl. Table~\ref{tab:data_characteristics}. The study was conducted in accordance with institutional and national ethical standards. Our recordings were obtained in a patient examination room during a routine clinical \mds Assessment using a consumer-grade mobile device (iPad) mounted on a tripod in a standardized examination room where patients performed standardized motor tasks while a clinician guided them. All participants provided written informed consent for the use of de-identified videos prior to data collection. Patients were instructed to arrive following overnight withdrawal of dopaminergic medications ($\geq$ 12 hours) to undergo the initial \mds assessment in the OFF state, and were later re-evaluated in the ON state after resuming their usual dopaminergic medications. Standardized \mds motor tasks for each patient were recorded in the 'OFF' and 'ON' dopaminergic medication state during a single clinic visit.

\begin{table}[H]
\centering
\small
\begin{tabularx}{\columnwidth}{@{}Xr@{}}
\toprule
\textbf{Characteristic} & \textbf{Value} \\
\midrule
Number of participants & 48 \\
Age (mean $\pm$ SD, years) & $66.35 \pm 8.63$ \\
Age (median, years) & 67.00 \\
Male & 26 \\
Female & 22 \\
Height (mean $\pm$ SD, m) & $1.680 \pm 0.091$ \\
\bottomrule
\end{tabularx}
\caption{\textbf{Demographics of the dataset.} In this table, we describe characteristics of the dataset such as number of participants, age, and gender.}
\label{tab:data_characteristics}
\end{table}

We consider eight \mds motor tasks: \textit{Finger Tapping,
Hand Movement, Pronation--Supination, Toe Tapping,
Leg Agility, Arising from Chair, Gait, and Postural
Stability}. Five are assessed bilaterally (left
and right), resulting in 13 task-side assessments
per medication condition. Raters were
aware of medication status but assigned scores
independently. All videos were independently rated by three expert raters yielding \NUMVIDEOS videos (25,920 seconds of video) and \NUMRATINGS ratings as seen in Suppl. Table \ref{tab:dataset_flowchart} and average ratings per task can be found in Suppl. Table \ref{tab:rater_statistics} and \ref{supp:mds_task_characteristics}.

\begin{table}[H]
\centering
\small
\begin{tabularx}{\columnwidth}{@{}Xcc@{}}
\toprule
\textbf{\mds Item} & \textbf{ON} & \textbf{OFF} \\
\midrule
Finger Tapping         & 1.28 & 1.91 \\
Hand Movement          & 1.21 & 1.71 \\
Pronation--Supination  & 1.25 & 1.81 \\
Toe Tapping            & 1.57 & 2.08 \\
Leg Agility            & 1.07 & 1.56 \\
Arising from Chair     & 0.39 & 0.88 \\
Gait                   & 1.01 & 1.67 \\
Postural Stability     & 0.66 & 1.31 \\
\bottomrule
\end{tabularx}
\caption{\textbf{Average \mds item scores across three raters.} The average \mds score per assessment across all patients for both ON and OFF medication. We see that averages range from 0.39 for \textit{Arising from Chair} in ON medication to 2.08 for \textit{Toe Tapping} OFF medication.}
\label{supp:mds_task_characteristics}
\end{table}

\begin{table}[t]
\centering
\small
\setlength{\tabcolsep}{5pt}
\renewcommand{\arraystretch}{1.1}
\begin{tabular}{@{}lcccc@{}}
\toprule
\textbf{MDS-UPDRS Task} &
\textbf{Rater 1} &
\textbf{Rater 2} &
\textbf{Rater 3} &
\textbf{Overall} \\
\midrule
Finger Tapping
& 1.49 (0, 4) & 1.56 (0, 4) & 1.90 (0, 4) & 1.60 (0, 4) \\
Hand Movement
& 1.32 (0, 4) & 1.61 (0, 3) & 1.68 (0, 3) & 1.46 (0, 4) \\
Pronation--Supination
& 1.49 (0, 4) & 1.64 (0, 4) & 1.53 (0, 4) & 1.53 (0, 4) \\
Toe Tapping
& 1.69 (0, 4) & 1.96 (0, 4) & 2.05 (0, 4) & 1.83 (0, 4) \\
Leg Agility
& 1.18 (0, 4) & 1.40 (0, 4) & 1.56 (0, 4) & 1.32 (0, 4) \\
Arising from Chair
& 0.45 (0, 4) & 0.95 (0, 4) & 0.79 (0, 3) & 0.63 (0, 4) \\
Gait
& 1.41 (0, 4) & 1.05 (0, 4) & 1.47 (0, 4) & 1.35 (0, 4) \\
Postural Stability
& 0.86 (0, 4) & 1.17 (0, 4) & 1.15 (0, 4) & 0.99 (0, 4) \\
\bottomrule
\end{tabular}
\caption{\textbf{Expert motor severity rating averages across 3 raters.}
Mean (minimum, maximum) \mds scores
across three expert raters for eight motor assessment categories. Bilateral task ratings are pooled across left and right sides and ON and OFF medication conditions are combined. To see the average of all ratings per medication state, see Suppl. Table \ref{supp:mds_task_characteristics}. Variability can be seen among the raters just by examining the averages and the maximum scores per task.}
\label{tab:rater_statistics}
\end{table}

\begin{table}[ht]
\centering
\renewcommand{\arraystretch}{1}
\begin{tabular}{|l|c|c|}
\hline
\textbf{Task} &
\parbox[c][1.2cm][c]{2cm}{\centering \textbf{ON Meds} \\ \textbf{Videos}} &
\parbox[c][1.2cm][c]{2cm}{\centering \textbf{OFF Meds} \\ \textbf{Videos}} \\
\hline

Finger Tapping        & 2 & 2 \\
Hand Movement         & 2 & 2 \\
Pronation--Supination & 2 & 2 \\
Toe Tapping           & 2 & 2 \\
Leg Agility           & 2 & 2 \\
Gait                  & 1 & 1 \\
Arising from Chair    & 1 & 1 \\
Postural Stability    & 1 & 1 \\
\textbf{Total (L/R) }  & 13 & 13 \\
\hline

\multicolumn{3}{|l|}{\textbf{Patients:} 48 \quad (Train: 80\%, Validation: 10 \%, Test: 10\%)} \\
\multicolumn{3}{|l|}{\textbf{Videos:} 1,248} \\
\multicolumn{3}{|l|}{\textbf{Raters per video:} 3} \\
\multicolumn{3}{|l|}{\textbf{Total ratings:} 3,744} \\
\hline
\end{tabular}
\caption{\textbf{Dataset Flowchart.} Table demonstrates how many videos were collected in each medication state for each task. All tasks that are assessed bilaterally (left and right) have two ratings, respectively. All other axial tasks have one rating per video. }
\label{tab:dataset_flowchart}
\end{table}

\FloatBarrier

\section{Task Complexity Cues}
We defined visual task rating complexity as the number of movement characteristics that raters must monitor simultaneously evaluate to assign a score taken directly from the \mds guidelines (see Supplementary Table \ref{tab:mds_updrs_cues}). The movement characteristics are observable cues such as speed, amplitude, rhythm, hesitations, and interruptions. Task complexity ranges from  \textit{Arising from chair} task require evaluation of two cues (use of arms, rising speed), whereas the  \textit{Gait} task requires the evaluation of seven cues (stride amplitude, stride speed, foot lift, heel strike, turning, arm swing, use of assistive device). Thus, the task complexity measure captures the number of visual cues based on evaluating movement characteristics involved in rating which can be used to investigate the consensus-complexity tradeoff. 

\begin{table}[H]
\centering
\scriptsize
\setlength{\tabcolsep}{3pt}
\renewcommand{\arraystretch}{1.05}

\begin{tabularx}{\columnwidth}{@{}p{0.24\columnwidth}X@{}}
\toprule
\textbf{Task} & \textbf{Cues Tracked} \\
\midrule

Gait
& Stride amplitude, speed, foot lift, heel strike,
turning, arm swing, walking aid (7). \\

\midrule

Finger Tapping
& Speed, amplitude, hesitations, halts,
amplitude decrement, rhythm (6). \\

Hand Movements
& Speed, amplitude, hesitations, halts,
amplitude decrement, rhythm (6). \\

Pronation--Supination
& Speed, amplitude, hesitations, halts,
amplitude decrement, rhythm (6). \\

Toe Tapping
& Speed, amplitude, hesitations, halts,
amplitude decrement, rhythm (6). \\

Leg Agility
& Speed, amplitude, hesitations, halts,
amplitude decrement, rhythm (6). \\

\midrule

Postural Stability
& Backward steps, falling, recovery posture (3). \\

Arising from Chair
& Arm assistance, speed of rise (2). \\

\bottomrule
\end{tabularx}

\caption{\textbf{MDS-UPDRS-III task complexity.}
Each task is mapped to observable cues based on clinical
scoring guidelines. Complexity is defined as the number
of cues considered during assessment. Tasks are listed
in decreasing order of complexity.\textit{Finger Tapping, Hand Movement, Pronation-Supination, Toe Tapping, and Leg Agility} are all assessed bilaterally (L/R).}
\label{tab:mds_updrs_cues}
\end{table}


\section{Clinically Informed Kinematic Features}
\label{supp:kinematic_features}
We construct task-specific motion signals from pose trajectories to focus model inference on clinically relevant kinematics, guided by the \mds guidelines as shown in Suppl. Table \ref{tab:clinical_features}. First, for each task, we isolated a subset of joints relevant for clinical scoring, and constructed task-specific signals from these joint trajectories (see Suppl. Table \ref{tab:ts_feat_ext}). For example, finger tapping relies on the thumb and index finger movement, pronation–supination on wrist rotation, and leg agility on vertical knee displacement. Our targeted approach minimizes the inclusion of movements irrelevant to each task (e.g., trunk motion during finger tapping), which can introduce noise. 

We computed a set of kinematic features based on the \mds guidelines that emphasize motion characteristics such as speed, amplitude, rhythm, smoothness, and the slowing of movement across a repetitive motion. The resulting features provide interpretable global movement descriptors that complement the local temporal representations learned by \parq's CNN branch.

\begin{table}[H]
\centering
\scriptsize
\setlength{\tabcolsep}{3pt}
\renewcommand{\arraystretch}{1.35}

\begin{tabularx}{\columnwidth}{
    @{}
    >{\raggedright\arraybackslash}p{0.36\columnwidth}
    >{\raggedright\arraybackslash}X
    @{}
}
\toprule
\textbf{Task} & \textbf{Motion Signal} \\
\midrule

3.4 Finger Tapping &
$\|\mathbf{p}_{\mathrm{thumb}}(t)
-\mathbf{p}_{\mathrm{index}}(t)\|_2$ \\

3.5 Hand Movement &
$\frac{1}{n}\sum_{j=1}^{n}
\|\mathbf{p}_j(t)-\mathbf{p}_{\mathrm{palm}}(t)\|_2$ \\

3.6 Pronation--Supination &
$y_{\mathrm{wrist}}(t)-y_{\mathrm{wrist}}(t_0)$ \\

3.7 Toe Tapping &
$y_{\mathrm{toe}}(t)-y_{\mathrm{toe}}(t_0)$ \\

3.8 Leg Agility &
$y_{\mathrm{knee}}(t)-y_{\mathrm{knee}}(t_0)$ \\

3.9 Arising from Chair &
$y_{\mathrm{torso}}(t)-y_{\mathrm{torso}}(t_0)$ \\

3.10 Gait &
$d_{\mathrm{step}}(t_s)-d_{\mathrm{step}}(t_0)$ \\

3.12 Postural Stability &
$y_{\mathrm{torso}}(t)
-y_{\mathrm{torso}}(t_{\mathrm{pull}})$ \\

\bottomrule
\end{tabularx}

\caption{\textbf{Task-specific motion signals.}
Kinematic signals derived from pose-estimated landmarks
for each MDS-UPDRS-III motor task.}
\label{tab:ts_feat_ext}
\end{table}


\begin{table}[H]
\centering
\small
\setlength{\tabcolsep}{3pt}
\renewcommand{\arraystretch}{1.15}

\begin{tabularx}{\columnwidth}{
    @{}
    >{\raggedright\arraybackslash}p{0.33\columnwidth}
    >{\raggedright\arraybackslash}X
    @{}
}
\toprule
\textbf{Clinical Characteristic} &
\textbf{Quantitative Descriptors} \\
\midrule

Speed &
Velocity, acceleration \\

Amplitude &
Mean displacement, amplitude variability \\

Rhythm &
Frequency, inter-cycle intervals, period range \\

Decrement &
Amplitude and velocity decay \\

Smoothness &
Jerk \\

Interruptions &
Pauses or disrupted movement cycles \\

\bottomrule
\end{tabularx}

\caption{\textbf{Clinically informed kinematic features.}
Quantitative motion features corresponding to clinical
movement cues assessed in MDS-UPDRS-III.}
\label{tab:clinical_features}
\end{table}

\subsection{Multi-Rater Distribution-Aware Loss Function}
\label{supp:multi_rater_loss}
We provide the derivation for our proposed multi-rater distribution-aware loss function that we introduce in Eq.~\ref{eq:joint_obj}. 
\paragraph{Empirical expert-rating distribution.}
For each of the $N$ video assessments, we create $q_i$, 
an empirical distribution from $R=3$ expert ratings:
\begin{equation}
\label{eq:supp_empirical_dist}
    q_i(k)=\frac{1}{R}\sum_{r=1}^{R}
    \mathbb{I}[y_i^{(r)}=k],
\end{equation}
where $y_i^{(r)}\in\{0,\ldots,K-1\}$ is the rating
assigned by expert $r$ to assessment $i$,
$K=5$ is the number of severity classes, and
$\mathbb{I}[\cdot]$ is the indicator function.


\paragraph{Distribution supervision.}
Let $p_i(k)$ denote the predicted probability of
severity class $k$. The average negative log-likelihood of the
expert ratings for assessment $i$ is
\begin{align}
    \ell_{\mathrm{dist},i}
    &=-\frac{1}{R}\sum_{r=1}^{R}
    \log p_i(y_i^{(r)}) \\
    &=-\sum_{k=0}^{K-1}q_i(k)\log p_i(k).
\end{align}
Averaging across $N$ assessments yields
the distribution cross-entropy loss:
\begin{equation}
\label{eq:supp_dist_loss}
    \mathcal{L}_{\mathrm{dist}}
    =-\frac{1}{N}\sum_{i=1}^{N}
    \sum_{k=0}^{4}q_i(k)\log p_i(k).
\end{equation}
This encourages predicted probabilities to
match the observed frequencies of expert ratings.

\paragraph{Expected severity supervision.}
The observed and predicted mean severities are
\begin{equation}
    \mu_i=\sum_{k=0}^{4}kq_i(k)
    =\frac{1}{R}\sum_{r=1}^{R}y_i^{(r)},
    \qquad
    \hat{\mu}_i=\sum_{k=0}^{4}kp_i(k).
\end{equation}
We penalize their difference using the SmoothL1
(Huber-type) function:
\begin{equation}
\label{eq:supp_smoothl1}
    \rho_\beta(e)=
    \begin{cases}
    \dfrac{e^2}{2\beta}, & |e|<\beta,\\[6pt]
    |e|-\dfrac{\beta}{2}, & |e|\geq\beta,
    \end{cases}
\end{equation}
where $e=\hat{\mu}_i-\mu_i$ and $\beta=0.5$.
The expected severity loss is
\begin{equation}
\label{eq:supp_mean_loss}
    \mathcal{L}_{\mu}
    =\frac{1}{N}\sum_{i=1}^{N}
    \rho_\beta(\hat{\mu}_i-\mu_i).
\end{equation}

\paragraph{Joint learning objective.}
Combining both terms yields:
\begin{equation}
\label{eq:supp_total_loss}
    \mathcal{L}_{\mathrm{total}}
    =\mathcal{L}_{\mathrm{dist}}
    +\lambda_{\mu}\mathcal{L}_{\mu},
\end{equation}
We set $\lambda_{\mu}=1$. Both loss terms supervise the same predicted ordinal distribution
$\mathbf{p}_i$, so that \parq can jointly
learn expert rating variability and
expected motor severity.

\section{Expert Rating Distribution Predictions}
\begin{figure*}
    \centering
    \includegraphics[width=1\linewidth]{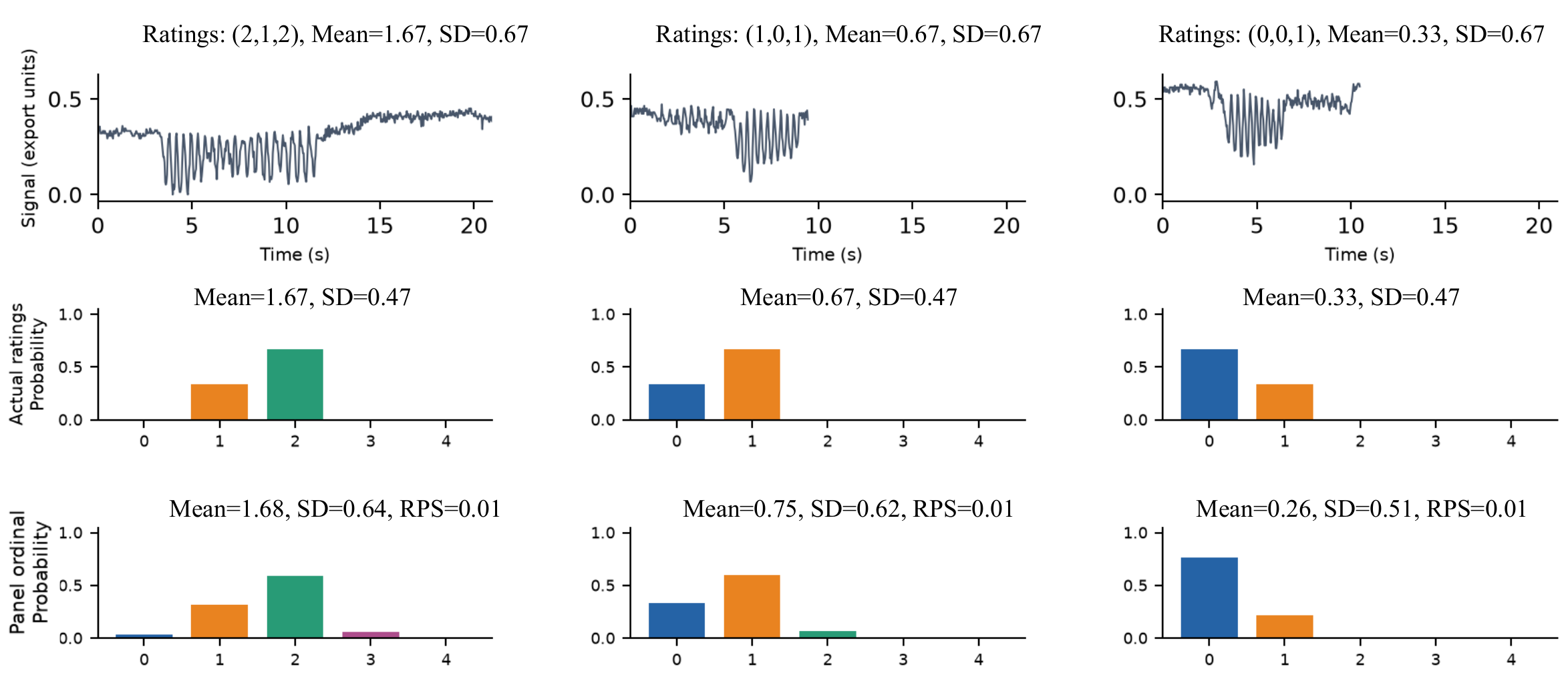}
    \caption{\textbf{\parq predicts video-specific expert disagreement despite same rater variability.} Two \textit{Toe Tapping} videos illustrate motion signals, empirical expert rating distributions, and \parq predicted distributions. \parq predicts severity with high accuracy across all patients with varying levels of severity.}
    \label{fig:supp_toe}
\end{figure*}

We first show in Figure~\ref{fig:supp_toe}  that \parq predicts severity with a high accuracy for patients across the severity levels, even with the same agreement. 

\begin{figure}[ht]
        \centering
        \includegraphics[height=0.5\linewidth]{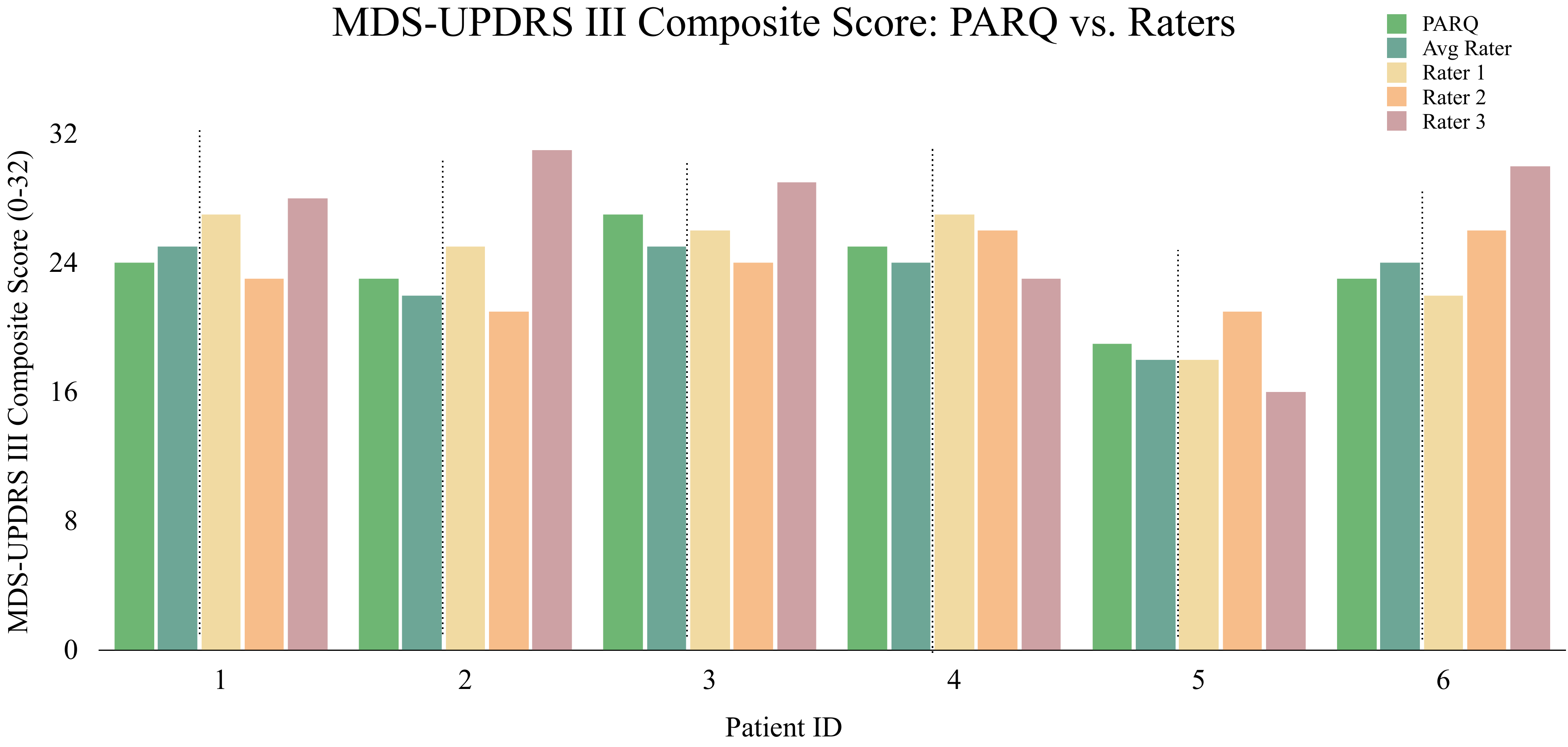}
        \caption{\textbf{Comparison of PARQ and rater (both average and individual) composite motor scores across patients} Bars represent the predicted, averaged, and individual composite \mds scores for a subset of individuals (randomly selected from the test set of patients). The predicted composite score generally tracks closely with the average of the three human raters. Higher divergence is associated with larger variability across raters, illustrating that disagreement between raters naturally limits how closely any model can match the average rater on every patient.
        }
        \label{fig:composite_scores}
\end{figure}

As the clinical interpretation of motor impairment depends on the composite \mds score, evaluating how our task specific predictions aggregate into a total composite score and how our PARQ-derived composite compares with rater composite scores is a critical validation step. Suppl. Fig. \ref{fig:composite_scores} compares the predicted PARQ \mds composite score with the individual  and averaged rater scores for a subset of patients. PARQ's predictions closely follow the mean of the three raters across the cohort, even in cases with substantial inter-rater disagreement. We observe a structural limit in evaluation: when inter-rater variability is high, no single model can simultaneously agree with all raters. Nevertheless, the tight alignment between the predicted and average composite score suggests we effectively capture rater consensus on overall motor disease severity.  The findings motivate modeling expert rating distributions rather than relying on aggregate scores. 

\section{ON vs OFF} \label{supp:on_off}

We next evaluated model behavior during ‘ON’ and ‘OFF’ dopaminergic medication conditions. We separately train and evaluate models using assessments collected under ON and OFF medication conditions. Across all tasks, mean accuracy differed by less than 5\% between medication states, yet residual distributions broadened during ‘off’ examination (Suppl. Table \ref{tab:on_off_comparison}). Suppl. Table \ref{tab:on_off_comparison} further reports Within-One accuracy, Disagreement-Aware accuracy, ranked probability score (RPS), and expected severity mean absolute error (ES-MAE) across eight \mds motor tasks, stratified by medication state. We find that performance varies across tasks and medication states. We see that ON medication yields higher Within-One accuracy and RPS for appendicular tasks (\textit{Finger Tapping, Pronation-Supination, Toe Tapping, and Leg Agility}). In contrast, ON medication produces lower RPS for axial tasks like \textit{Arising from Chair} and \textit{Gait}. Our findings suggest that medication state can influence the difficulty of severity estimation and expert disagreement in a task-dependent manner.

\newcommand{\best}[1]{\colorbox{green!20}{\textbf{#1}}}

\begin{table*}[t]
\centering
\small
\begin{tabular*}{\textwidth}{
@{\extracolsep{\fill}}lcccccccc@{}}
\toprule
\textbf{Condition} &
\shortstack{\textbf{Finger}\\\textbf{Tapping}} &
\shortstack{\textbf{Hand}\\\textbf{Movement}} &
\shortstack{\textbf{Pronation--}\\\textbf{Supination}} &
\shortstack{\textbf{Toe}\\\textbf{Tapping}} &
\shortstack{\textbf{Leg}\\\textbf{Agility}} &
\shortstack{\textbf{Arising}\\\textbf{from Chair}} &
\textbf{Gait} &
\shortstack{\textbf{Postural}\\\textbf{Stability}} \\
\midrule

\multicolumn{9}{c}{
\textbf{Within-One Accuracy $\uparrow$}
} \\
\midrule
OFF
& 0.90 & 0.99 & 0.90 & 0.95
& 0.85 & 0.99 & 0.90 & 0.78 \\

ON
& 0.85 & 0.85 & 0.71 & 0.95
& 0.80 & 0.90 & 0.85 & 0.72 \\

\midrule
\multicolumn{9}{c}{
\textbf{Mean Severity Within Predicted $\mu \pm \sigma$ (\%) $\uparrow$}
} \\
\midrule
OFF
& 88.9 & 92.2 & 92.2 & 96.7
& 91.1 & 82.2 & 90.7 & 60.5 \\

ON
& 81.1 & 87.8 & 87.8 & 90.0
& 84.4 & 93.3 & 97.7 & 61.9 \\

\midrule
\multicolumn{9}{c}{
\textbf{Ranked Probability Score (RPS) $\downarrow$}
} \\
\midrule
OFF
& 0.104 & 0.099 & 0.086 & 0.079
& 0.079 & 0.105 & 0.101 & 0.173 \\

ON
& 0.107 & 0.088 & 0.094 & 0.094
& 0.083 & 0.060 & 0.074 & 0.175 \\

\midrule
\multicolumn{9}{c}{
\textbf{Expected Severity MAE (ES-MAE) $\downarrow$}
} \\
\midrule
OFF
& 0.683 & 0.657 & 0.583 & 0.497
& 0.561 & 0.712 & 0.728 & 1.181 \\

ON
& 0.769 & 0.628 & 0.713 & 0.659
& 0.652 & 0.413 & 0.496 & 0.990 \\

\bottomrule
\end{tabular*}

\caption{\textbf{Effect of medication condition on motor severity and expert rating distribution prediction.}
We separately train and evaluate \parq under ON and OFF medication conditions across eight \mds motor tasks. We report Within-One accuracy, the percentage of assessments whose mean expert rating falls within the predicted severity mean $\pm$ standard deviation, normalized ranked probability score (RPS), and expected severity mean absolute error (ES-MAE).}
\label{tab:on_off_comparison}
\end{table*}

\section{Baselines} \label{supp:baselines}

We evaluate \parq against existing approaches for automated PD motor severity assessment and assess its generalizability on an external multi-rater dataset.

\paragraph{Comparison with PECoP.}
We compare \parq against PECoP~\cite{dadashzadeh_pecop_2024}, a 3D-CNN baseline and report Within-One accuracy and disagreement-aware accuracy. As shown in Table~\ref{tab:pecop_comparison}, \parq outperforms PECoP across all four evaluated tasks on both metrics.

\begin{table*}[t]
\centering
\begingroup
\small
\setlength{\fboxsep}{0.5pt}
\renewcommand{\arraystretch}{1.2}

\newcommand{\second}[1]{%
  \colorbox{yellow!25}{\textbf{#1}}}

\begin{tabular*}{\textwidth}{
@{\extracolsep{\fill}}lcccccccc@{}}
\toprule
\textbf{Model} &
\shortstack{\textbf{Finger}\\\textbf{Tapping}} &
\shortstack{\textbf{Hand}\\\textbf{Movement}} &
\shortstack{\textbf{Pronation--}\\\textbf{Supination}} &
\shortstack{\textbf{Toe}\\\textbf{Tapping}} &
\shortstack{\textbf{Leg}\\\textbf{Agility}} &
\shortstack{\textbf{Arising}\\\textbf{from Chair}} &
\textbf{Gait} &
\shortstack{\textbf{Postural}\\\textbf{Stability}} \\
\midrule

\multicolumn{9}{c}{\textbf{Within-One Accuracy (\%) $\uparrow$}} \\
\midrule

PECoP \cite{dadashzadeh_pecop_2024}
& 65.0 & 72.2 & -- & --
& 65.6 & -- & 86.5 & -- \\

\textbf{\parq}
& 89.0 & 95.0 & 79.0
& 95.0 & 88.0 & 93.0
& 87.0 & 74.0 \\

\midrule
\multicolumn{9}{c}{\textbf{Disagreement-Aware Accuracy (\%) $\uparrow$}} \\
\midrule

PECoP \cite{dadashzadeh_pecop_2024}
& 28.9 & 25.0 & -- & --
& 30.0 & -- & 45.4 & -- \\

\textbf{\parq}
& 81.0 & 94.0 & 90.0
& 93.0 & 86.0 & 91.0
& 87.0 & 74.0 \\

\bottomrule
\end{tabular*}
\endgroup

\caption{\textbf{Comparison with PECoP}
Within-one accuracy and disagreement-aware accuracy
across eight MDS-UPDRS Part III motor assessments.
Dashes indicate tasks that the baseline is not adapted for.}
\label{tab:pecop_comparison}
\end{table*}

\begin{table}[t]
\centering
\small
\begin{tabular*}{\columnwidth}{@{\extracolsep{\fill}}lcc@{}}
\toprule
Model & Within-One Acc $\downarrow$ & Disagreement-Aware Acc (\%) \\
\midrule
Rater 1 & 0.573 & 79.3 \\
Rater 3 & 0.560 & 78.3 \\
Rater 4 & 0.577 & 55.0 \\
PARQ & \textbf{0.545} & \textbf{92.4} \\
\bottomrule
\end{tabular*}
\caption{\textbf{We demonstrate that our disagreement-aware loss objective captures the expert rating distribution even on an external PD cohort.}
ROC-HCI finger-tapping results on 489 recordings.
ES-MAE targets the mean of three expert ratings.
Accuracy is the percentage of expert means within the predicted mean $\pm$ predicted distribution standard deviation. Individual Raters Model learns from the average of all three raters.}
\label{tab:roc_hci_results}
\end{table} 
\paragraph{External validation on ROC-HCI.}
We further evaluate \parq on the ROC-HCI finger-tapping dataset to investigate multi-rater learning in an independent PD cohort by comparing ES-MAE and disagreement-aware accuracy on models trained on individual raters and \parq. As shown in Table~\ref{tab:roc_hci_results}, \parq achieves an ES-MAE of 0.545 and disagreement-aware accuracy of 92.4\%, outperforming the individual-rater comparisons.


\section{Clinical Interpretability} \label{supp:clinical_interp}

We investigate how our clinically informed features demonstrate a relationship between movement characteristics assessed during \mds tasks and \parq's predicted motor severity.

\begin{figure*}[t]
    \centering
    \includegraphics[width=0.95\textwidth]
    {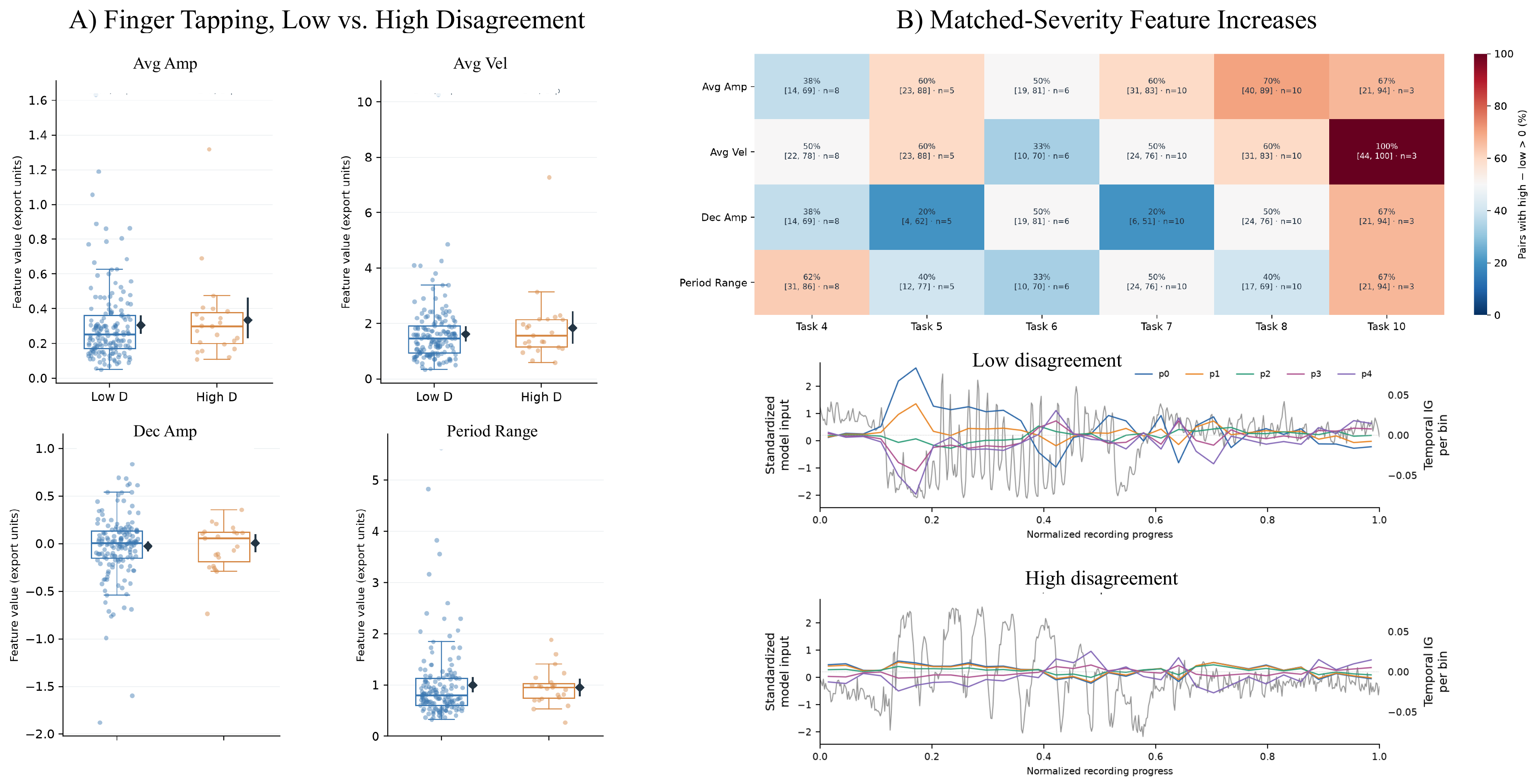}

    \caption{\textbf{Individual kinematic features exhibit
    substantial overlap across recordings with different
    levels of expert disagreement.}
    Distributions of average amplitude, velocity,
    amplitude decrement, and period range in low- and
    high-disagreement finger-tapping recordings.
    Although differences in central tendency are observed
    for some features, the distributions overlap
    substantially. Severity-matched comparisons across
    six motor tasks further show heterogeneous directions
    of feature differences, with no single kinematic
    characteristic consistently increasing or decreasing
    in high-disagreement recordings. Percentages represent
    the proportion of matched pairs in which a feature
    is greater in the high-disagreement recording, with
    95\% confidence intervals and sample sizes indicated.}

    \label{fig:finger_tapping_interp}
\end{figure*}

\paragraph{Kinematic characteristics and expert disagreement.}
We first examine whether individual movement characteristics differ between recordings with low and high expert disagreement. Figure~\ref{fig:finger_tapping_interp} compares feature distributions for Finger Tapping and severity-matched recordings. Although some differences are observed, substantial overlap exists between disagreement groups, and no single feature consistently distinguishes high-disagreement recordings. This suggests that expert disagreement cannot be attributed to a single movement characteristic but may arise from the integration of multiple clinical cues. 

\begin{figure*}
    \centering
    \includegraphics[width=1\linewidth]{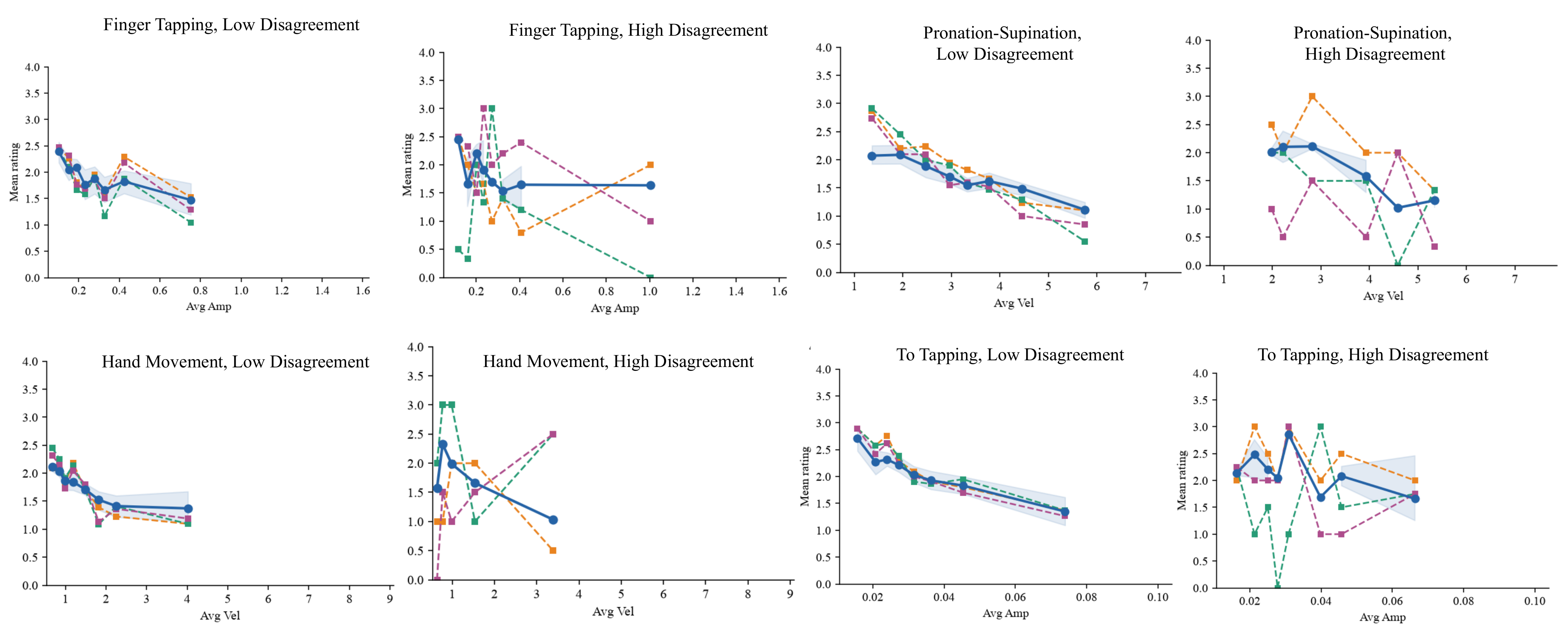}
    \caption{\textbf{Expert disagreement influences the relationship between movement characteristics and predicted severity.} Predicted mean severity is plotted against clinically relevant kinematic features for \textit{Finger Tapping}, \textit{Hand Movement}, \textit{Pronation–Supination}, and \textit{Toe Tapping}, stratified by low and high expert disagreement. Low-disagreement samples exhibit more consistent relationships between movement characteristics and severity, while high-disagreement samples show greater variability across predictions.}
    \label{fig:supp_appen_low_high}
\end{figure*}

\paragraph{Disagreement-dependent severity relationships.}
Figure~\ref{fig:supp_appen_low_high} examines relationships between clinically relevant kinematic features and predicted mean severity across four appendicular tasks, stratified by low and high disagreement. Low-disagreement recordings generally exhibit more consistent feature-severity relationships, whereas high-disagreement recordings show greater variability. These findings suggest that the relationship between individual movement characteristics and clinical severity becomes less consistent when expert agreement is lower.

\begin{figure}
    \centering
    \includegraphics[width=1\linewidth]{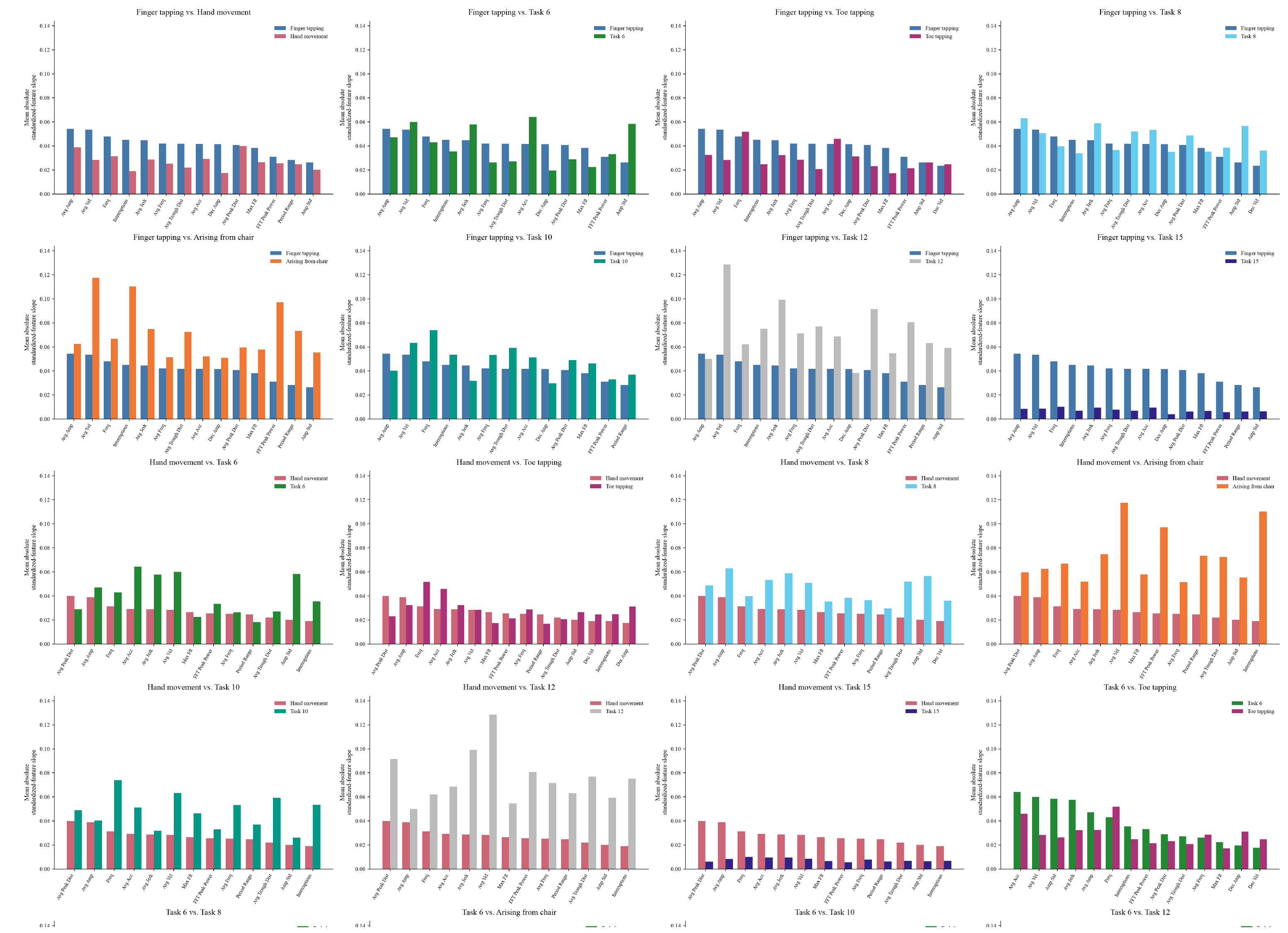}
    \caption{\textbf{Task-specific sensitivity to clinically informed movement features.} Comparison of feature sensitivity across \mds motor assessments reveals that the relative importance of kinematic features varies by task. Each panel compares the sensitivity of predicted severity to individual movement features for two tasks, highlighting task-dependent differences in how movement characteristics contribute to severity estimation.}
    \label{fig:supp_all_task_feat_sens}
\end{figure}

\paragraph{Ordinal calibration and feature sensitivity.}
We additionally assess the sensitivity of severity predictions to individual kinematic features. 
Figure~\ref{fig:supp_all_task_feat_sens} compares feature sensitivity across motor assessments, showing that the relative influence of movement characteristics varies by task. Together, these analyses demonstrate that \parq captures task-dependent relationships between clinically informed motion features and predicted severity, while highlighting the complexity of expert disagreement.

%

%

\end{document}